%% file: main.tex
\pdfoutput=1

\documentclass[10pt,twocolumn,letterpaper]{article}

\ifdefined\pdfsuppressptexinfo\pdfsuppressptexinfo=-1\fi

\usepackage[T1]{fontenc}
\usepackage[pagenumbers]{cvpr}
\usepackage{booktabs}
\usepackage{xcolor}
\usepackage{colortbl}

\input{preamble}

\definecolor{cvprblue}{rgb}{0.21,0.49,0.74}
\usepackage[pagebackref,breaklinks,colorlinks,allcolors=cvprblue]{hyperref}

\title{RigSplat: Joint Scene and Rig Refinement for \\ Multi-Sensor Driving Simulation}

\author{Tung Phan-Minh \quad Yunhao Ba \quad Hongyu Xu \quad Eric M. Wolff \quad Benjamin Snyder\\
General Motors}
\makeatletter
\patchcmd{\@maketitle}{\vspace*{12pt}}{\vspace*{-2pt}}{}{\PackageError{authors}{title block patch failed}{}}
\makeatother

\begin{document}
\maketitle
\input{sec/0_abstract}
\input{sec/1_intro}

\begin{figure*}[t]
    \centering
    \includegraphics[width=\linewidth]{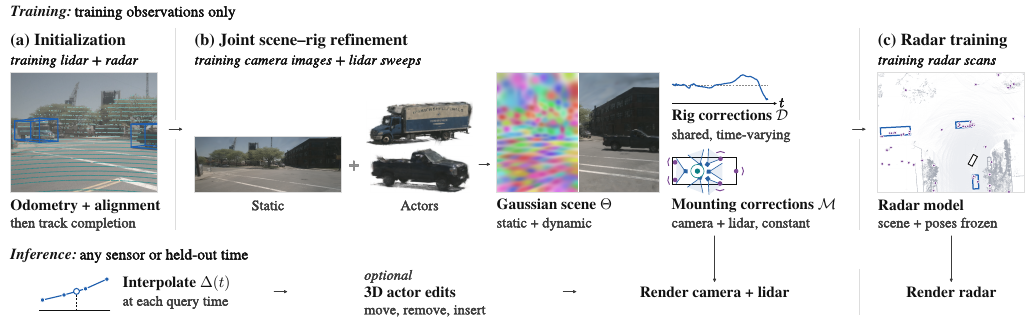}\vspace{-4pt}
    \caption{\textbf{\name{} overview.}
    \textbf{(a)} Lidar odometry, alignment to the recorded trajectory, dataset-specific initialization and, on nuScenes, bundle adjustment correct all sensors and actor boxes, and training lidar and radar extend actor tracks.
    \textbf{(b)} Camera and lidar jointly optimize the scene, shared rig corrections, and constant mounting corrections.
    \textbf{(c)} A radar model is fitted with the scene and rig frozen.}\vspace{-4pt}
    \label{fig:pipeline}
    \end{figure*}

\input{sec/2_related}
\input{sec/4_method}
\input{sec/5_experiments}

\input{sec/6_limitations}
\input{sec/7_llm_usage}
{
    \small
    \bibliographystyle{ieeenat_fullname}
    \bibliography{main}
}

\makeatletter\renewcommand*{\Hy@backout}[1]{}\makeatother
\input{sec/X_suppl_short}

\end{document}

%% file: preamble.tex
\usepackage{caption}
\usepackage{graphicx}
\usepackage{amsmath}
\usepackage{amssymb}
\usepackage{pifont}
\usepackage{booktabs}
\usepackage{multirow}
\usepackage{makecell}
\usepackage{xspace}
\usepackage{placeins}
\usepackage{needspace}
\usepackage{tikz}
\usetikzlibrary{positioning,arrows.meta,fit,calc}
\graphicspath{{figures/}}

\newif\ifradargen
\radargentrue

\newcommand{\name}{RigSplat\xspace}
\newcommand{\mrad}{\ensuremath{\,\text{mrad}}\xspace}
\newcommand{\dB}{\,dB\xspace}

%% file: sec/0_abstract.tex
\begin{abstract}

High-fidelity sensor simulation for autonomous driving relies on accurate vehicle poses to align asynchronous camera, lidar, and radar observations.
Errors in the poses recorded in public driving datasets degrade reconstruction quality.
We find that prior pose refinement methods recover only part of the lost quality.
Motivated by this finding, we propose \name{}, a dynamic Gaussian simulator that addresses pose errors at the rig level.
\name{} jointly refines the scene, the rig motion shared by all sensors, and the camera and lidar mountings.
Across PandaSet, Argoverse~2, and nuScenes, \name{} achieves state-of-the-art held-out camera reconstruction with competitive lidar fidelity.
Our rig refinement also generalizes beyond \name{}, improving held-out PSNR on all three datasets when integrated into SplatAD.
For downstream perception, pretrained detectors that use lidar score 2.2--9.3 points higher in nuScenes detection score on \name{} renders than on SplatAD renders, without fine-tuning.
To unify camera, lidar, and radar simulation in a single reconstructed scene, we learn a radar model with the camera--lidar reconstruction and rig held fixed.
The resulting radar detections achieve F1 comparable to NeuRadar on a challenging subset of nuScenes.
To our knowledge, \name{} is the first Gaussian splatting driving simulator to render camera, lidar, and radar, covering the main sensor modalities.
We will release our nuScenes poses and evaluation protocol.
\end{abstract}

%% file: sec/1_intro.tex
\section{Introduction}
\label{sec:intro}

\begin{figure*}[t]
    \centering
    \begin{minipage}[c]{0.63\linewidth}
        \includegraphics[width=\linewidth]{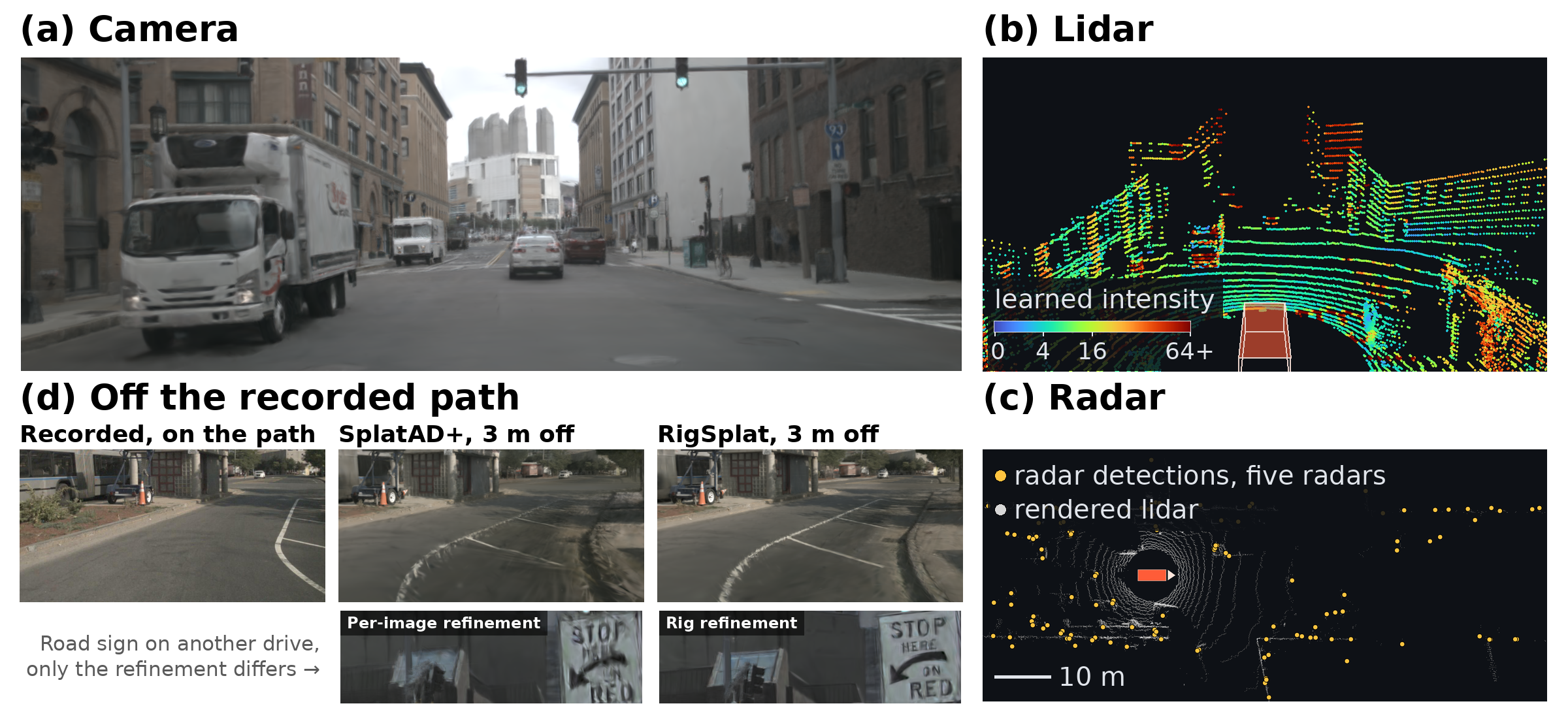}
    \end{minipage}\hfill
    \begin{minipage}[c]{0.35\linewidth}
    \caption{\textbf{RigSplat: rig-aware multi-sensor driving simulation.}
    (a)--(c) Camera, lidar and radar rendered by RigSplat from a public
    driving scene at the time of a held-out camera
    frame: (b) the lidar sweep from behind the car, colored by learned
    intensity; (c) each radar's nearest scan (within 0.04\,s) from above, over
    the rendered lidar in gray.
    (d) Front-camera images 3\,m off the recorded path: lane lines from SplatAD+ and \name{} beside the recorded image, and a road sign on another drive with per-image and with rig refinement, all else equal.}
    \label{fig:teaser}
    \end{minipage}
\end{figure*}

Sensor simulation for autonomous driving must reproduce the appearance, geometry and motion of real traffic across heterogeneous sensor arrays.
Reconstruction-based approaches turn recorded multimodal observations into explicit, dynamic 3D scenes for sensor replay, novel-view rendering and controlled scene variation \cite{yang2023unisim,tonderski2024neurad,hess2025splatad,chen2025omnire,yan2024streetgaussians,rafidashti2025neuradar}.
Reconstruction is challenging because vehicle rigs can combine multiple cameras, lidars, and radars with different viewpoints, fields of view, and capture times \cite{caesar2020nuscenes,fent2024truckscenes}.
RGB images, lidar sweeps and radar detections differ in sampling and visibility, yet must be explained by the same dynamic environment.
Rapid vehicle and actor motion compounds these differences: asynchronous captures, rolling-shutter readout, and lidar scanning distribute observations across time.
For autonomous-driving evaluation, the rendered observations must preserve the geometric and semantic cues used by downstream perception.
Incorrect rig poses corrupt these cues: lane lines break and fine detail blurs, as in \cref{fig:teaser}(d).

\begin{figure}[t]
    \centering
    \includegraphics[width=\linewidth]{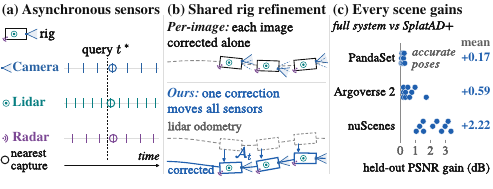}\vspace{-4pt}
    \caption{\textbf{\name} jointly refines a dynamic scene, camera/lidar mountings and a shared rig correction for asynchronous sensors.}\vspace{-4pt}
    \label{fig:concept}
\end{figure}

Pose optimization is central to this task because the geometry of every observation depends on the rig's shared motion and sensor mountings.
Static-scene calibration \cite{yang2024unical,herau2024gscalib,jung2026tlccalib} and independent per-image pose refinement \cite{tancik2023nerfstudio,tonderski2024neurad,hess2025splatad} are insufficient on their own for this reconstruction task: the former does not explain actor dynamics, while the latter does not enforce shared rig motion.
Residual pose or mounting errors can then be absorbed into scene geometry or appearance, fitting training views while degrading held-out and novel-view rendering.
Our insight is to couple dynamic scene reconstruction with refinement of the shared rig trajectory and camera/lidar mountings, evaluating rig and actor motion at each capture time (\cref{fig:concept}).

To realize this insight, we develop \textbf{\name{}}, a dynamic Gaussian system built around joint scene--rig refinement for camera, lidar and radar simulation (\cref{fig:pipeline}).
Starting from initial rig poses for the training sweeps, we jointly optimize the dynamic scene, camera and lidar mountings, and time-varying rig motion corrections, interpolated to each sensor's capture time and to held-out query times.
Track completion extends actor trajectories past their annotations using training lidar and radar, reducing premature disappearance from the reconstructed scene; a radar model is then fitted with the scene and rig fixed.

The full \name{} system improves held-out camera PSNR over SplatAD+\footnote{SplatAD+ is our stronger baseline, using the official code with per-image pose refinement and corrections interpolated to held-out times.} on all 30 scenes of SplatAD's benchmark, by 0.17--2.22\dB across PandaSet \cite{xiao2021pandaset}, Argoverse~2 \cite{wilson2021argoverse2} and nuScenes \cite{caesar2020nuscenes}.
Rig refinement beats per-image refinement on all 30 scenes, by 0.32\dB with all else equal, and lowers FID 3\,m to the side of the recorded path on 28 of them; it also improves on per-image refinement in SplatAD and NeuRAD.
Without fine-tuning, pretrained camera and lidar detectors score higher on our renders than on SplatAD+'s for objects within 30\,m at every viewpoint, by 4.8--9.3 NDS\footnote{nuScenes detection score.} points when they use lidar.

Our contributions are fourfold:
\begin{itemize}
\item We measure trajectory errors in published driving datasets, show that correcting them from training data alone improves held-out quality even with per-image refinement, and demonstrate that rig refinement is a drop-in improvement for other reconstruction frameworks.
\item We propose \name{}, a dynamic Gaussian simulator built on \textbf{joint scene--rig refinement} of the scene, shared rig motion, and camera and lidar mountings from asynchronous training observations.
\item To our knowledge, \name{} is the first Gaussian splatting driving simulator to render camera, lidar, and radar, covering the main sensor modalities for autonomous driving; its radar achieves F1 comparable to NeuRadar \cite{rafidashti2025neuradar} on nuScenes scenes selected for noisy poses and fast motion.
\item \name{} achieves state-of-the-art held-out camera reconstruction and competitive lidar fidelity across three driving datasets.
We will release corrected nuScenes poses and our evaluation protocol to support academic research.
\end{itemize}

%% file: sec/2_related.tex
\section{Related Work}
\label{sec:related}

\paragraph{Driving reconstruction and sensor simulation.}
Driving scenes can be reconstructed from recorded logs with neural radiance fields (NeRFs) \cite{mildenhall2020nerf,yang2023unisim,yang2024emernerf,tonderski2024neurad} or, faster and more scalably, with 3D Gaussian splatting (3DGS) \cite{kerbl20233dgs,yan2024streetgaussians,zhou2024drivinggaussian,zhou2024hugs,chen2025omnire,hess2025splatad}.
SplatAD \cite{hess2025splatad}, LiHi-GS \cite{kung2025lihigs}, SimULi \cite{turki2026simuli} and XSIM \cite{patakin2026xsim} use 3DGS to render camera and lidar.
For radar, NeuRadar \cite{rafidashti2025neuradar} adds radar detections to NeRF-based reconstruction\ifradargen{} and RadarGen \cite{borreda2026radargen} generates them from camera images by diffusion\fi, while Radar Fields \cite{borts2024radarfields}, RadarSplat \cite{kung2025radarsplat}, RF4D \cite{zhang2026rf4d}, 3D Point Splatting \cite{armouti2026pointsplat} and the concurrent DyRAD \cite{keidar2026dyrad} model radar power, scan images or signal tensors rather than detections.
\name extends SplatAD with joint scene--rig refinement and fits a radar model after camera--lidar reconstruction.

\begin{table}[t]
\centering
\footnotesize
\setlength{\tabcolsep}{2pt}
\setlength{\aboverulesep}{0.2ex}
\setlength{\belowrulesep}{0.35ex}
\newcommand{\pyes}{\ding{51}}
\newcommand{\pno}{\ding{55}}
\newcommand{\pna}{\textcolor{black!35}{--}}
\newcommand{\pval}[1]{\textit{#1}}
\begin{tabular*}{\linewidth}{@{\extracolsep{\fill}}lcccccc@{}}
\toprule
& \multicolumn{4}{c}{Pose refinement} & \multicolumn{2}{c}{Simulation} \\
\cmidrule(lr){2-5}\cmidrule(l){6-7}
Method & Ego path & Shared & Mountings & Held-out & Actors & Radar \\
\midrule
SOAC \cite{herau2024soac} & \pno & \pna & \pyes & \pna & \pno & \pno \\
UniCal \cite{yang2024unical} & \pno & \pna & \pyes & \pna & \pno & \pno \\
3DGS-Calib \cite{herau2024gscalib} & \pno & \pna & \pyes & \pna & \pno & \pno \\
TLC-Calib \cite{jung2026tlccalib} & \pno & \pna & \pyes & \pna & \pno & \pno \\
MOISST++ \cite{herau2026moisstpp} & \pyes & \pval{sync.} & \pyes & \pval{fit}\rlap{$^\ddagger$} & \pno & \pno \\
UC-NeRF \cite{cheng2024ucnerf} & \pyes & \pval{sync.} & \pyes & \pval{fit}\rlap{$^\ddagger$} & \pno & \pno \\
SplatAD \cite{hess2025splatad} & \pval{per image}\rlap{$^\dagger$} & \pno & \pno & \pval{none} & \pyes & \pno \\
NeuRadar \cite{rafidashti2025neuradar} & \pval{per image}\rlap{$^\dagger$} & \pno & \pno & \pval{none} & \pyes & \pyes \\
XSIM \cite{patakin2026xsim} & \pno & \pna & \pno & \pna & \pyes & \pno \\
NuRec \cite{nvidia2026nurec}$^\S$ & \pyes\rlap{$^\dagger$} & \pval{async.} & \pval{camera} & \pval{interp.} & \pyes & \pno\rlap{$^\P$} \\
\midrule
\textbf{\name} & \pyes & \pval{async.} & \pyes & \pval{interp.} & \pyes & \pyes \\
\bottomrule
\multicolumn{7}{@{}p{\linewidth}@{}}{\scriptsize\raggedright\arraybackslash
Ego path: vehicle trajectory;
Shared: one correction for all sensors, assuming synchronized sensors (sync.) or at each sensor's capture time (async.);
Mountings: sensor extrinsics;
Held-out: fitted to the query frame, interpolated, or none;
Actors: moving objects;
Radar: radar rendering;
$^\dagger$Available in the released code;
$^\ddagger$Images held out only after pose refinement;
$^\S$Rig calibration added in NuRec 26.09 (Sept.\ 2026), contemporaneous with this work;
$^\P$Reprojects recorded radar detections with a separate tool; renders no radar} \\
\end{tabular*}
\caption{\textbf{Pose refinement and simulation capabilities.}}
\label{tab:properties}
\end{table}

\paragraph{Pose refinement and system calibration.}
BARF \cite{lin2021barf}, NeRF$--$ \cite{wang2021nerfmm} and CF-3DGS \cite{fu2024cf3dgs} jointly optimize camera poses and scene geometry, and Nerfstudio \cite{tancik2023nerfstudio} refines poses per image.
Neural rendering also calibrates sensor rigs in space and time \cite{herau2024soac,yang2024unical}; 3DGS-Calib \cite{herau2024gscalib} and TLC-Calib \cite{jung2026tlccalib} learn constant lidar-to-camera extrinsics (3DGS-Calib also learns time offsets) in a static Gaussian scene with the lidar trajectory given (\cref{tab:properties}).
UC-NeRF \cite{cheng2024ucnerf} composes each camera's pose from a shared ego pose and an optimizable per-camera transform, refined by feature bundle adjustment before training a static NeRF from cameras alone.
MOISST++ \cite{herau2026moisstpp} also refines the rig's continuous-time trajectory, in a NeRF with moving actors masked, and in its benchmark fits pose corrections to all images, including held-out frames.
It assumes synchronized sensors and one pose per image.
Contemporaneous with this work, NuRec \cite{nvidia2026nurec} added a rig calibration mode in its 26.09 release.
It fits a B-spline correction to the rig trajectory, evaluated at each frame's own timestamps, and a fixed correction to each camera's mounting; lidar mountings stay as recorded.
\name instead starts from KISS-ICP lidar odometry~\cite{vizzo2023kissicp} on most datasets, learns one rig correction per training sweep of the reference lidar, corrects camera and lidar mountings, and renders radar (\cref{sec:rig-refinement,sec:sensors}).

\paragraph{World models and feed-forward reconstruction.}
Video world models generate driving observations under action, layout or language control, with some supporting both camera and lidar outputs \cite{hu2023gaia1,russell2025gaia2,nvidia2025cosmostransfer1,nvidia2025cosmosdrivedreams,jiang2026waymoworldmodel}.
Feed-forward reconstruction methods predict point maps or Gaussian scenes from multiple images in a single pass \cite{wang2024dust3r,tang2025mvdust3rplus,wang2025vggt,charatan2024pixelsplat}.
Rig3R~\cite{li2025rig3r} conditions on optional rig metadata to predict scene geometry and camera poses in one forward pass.
Instant NuRec reconstructs from cameras, but reports limitations in generalizing to unfamiliar rigs and capturing sub-second non-rigid motion \cite{nvidia2026instantnurec}.
Diffusion models also restore a fitted scene's renders, per image \cite{wu2025difix3d} or for all cameras of a time step jointly \cite{si2026drivefix}.
These systems do not demonstrate integrated camera, lidar, and radar simulation with shared rig-motion and sensor-mounting refinement.

\paragraph{Dynamic actors.}
LiHi-GS \cite{kung2025lihigs} refines actor poses separately for camera and lidar rendering to handle annotation errors and timing offsets, DenoiseGS \cite{linghu2026denoisegs} fits actor trajectories with B-splines, and IDSplat \cite{lindstrom2026idsplat} learns actors without annotations.
\name extends actor tracks past their annotations with training lidar and radar.

%% file: sec/4_method.tex
\section{Method}
\label{sec:method}

\name{} jointly optimizes a dynamic Gaussian scene, time-varying rig pose corrections shared by all sensors, and constant camera and lidar extrinsic corrections, using training camera and lidar observations (\cref{fig:pipeline}).
\subsection{Dynamic Gaussian Scene Representation}
\label{sec:scene}

As in SplatAD~\cite{hess2025splatad}, we represent the static environment
with 3D Gaussians and each moving actor with a separate set of Gaussians
that follows its trajectory (\cref{fig:pipeline}(b)).
The camera and lidar renderers model rolling shutter, lidar intensity and ray drop.
Actor poses and corrections are defined at training capture times, with a smoothness penalty and velocity coupling; appearance embeddings vary along the drive with temporal regularization; and a sky map indexed by viewing direction is composited behind the Gaussians with foreground opacity detached (\cref{sec:suppl_impl}).
We first extend each moving actor's track past its annotations with training lidar and radar, so visible actors do not vanish (\cref{sec:suppl_tracks}).
Let~$\Theta$ denote all scene, appearance, and actor parameters.
\subsection{Joint Scene--Rig Refinement}
\label{sec:rig-refinement}

\paragraph{Rig pose corrections.}

Let $\mathbf{T}_{Ws}(t)\in\mathrm{SE}(3)$ map coordinates from sensor $s$
to the world at time $t$.
We use the main lidar as the reference sensor, indexed by $r$.
We learn rig pose corrections at its training timestamps
$\mathcal{T}_{r}=\{\tau_k\}_{k=1}^{K}$.
At time $t$, a rig pose correction consists of a rotation
$\mathbf{Q}(t)\in\mathrm{SO}(3)$ and a translation
$\mathbf{d}(t)\in\mathbb{R}^{3}$.
Let $\mathbf{c}(t)$ be the reference lidar's position on the initial
trajectory, interpolated linearly between its training timestamps.
A sensor pose $\mathbf{T}$ with orientation $\mathbf{R}$ and position $\mathbf{p}$ is corrected as
\begin{equation}
\mathcal{A}_{t}(\mathbf{T})
=
\begin{bmatrix}
\mathbf{Q}(t)\mathbf{R}
&
\mathbf{c}(t)+\mathbf{d}(t)
+\mathbf{Q}(t)\bigl(\mathbf{p}-\mathbf{c}(t)\bigr)
\\
\mathbf{0}^{\top}&1
\end{bmatrix}.
\label{eq:rig-action}
\end{equation}
$\mathcal{A}_{t}$ moves all sensors, rotating them about the reference lidar, which stays fixed when $\mathbf{d}(t)=\mathbf{0}$.

We also learn one constant extrinsic correction per camera and lidar, $\mathcal{M}=\{\mathbf{M}_{s}\}$, adjusting its mounting on the rig; the reference lidar's is fixed to the identity.
Radar inherits the shared rig-motion correction with $\mathbf{M}_{s}=\mathbf{I}$, as its sparse, coarse returns cannot constrain milliradian mountings; its mount yaw is checked against its own Doppler before training.
We write the final corrected sensor pose as
\begin{equation}
\mathcal{P}_{s,t}
=
\mathcal{A}_{t}\bigl(\overline{\mathbf{T}}_{Ws}(t)\bigr)\,\mathbf{M}_{s},
\label{eq:corrected-pose}
\end{equation}
for initial pose $\overline{\mathbf{T}}_{Ws}(t)$ (\cref{eq:rig-initialization}), treating the rig as rigid.
A car pose error moves all sensors alike, so the lidar and every camera constrain one shared correction together, whereas a per-image correction is fitted to one image and the scene absorbs what it misses; a separate correction per sensor loses 0.56\dB on all 30 benchmark scenes (\cref{tab:ablations}).

\paragraph{Lidar-based pose initialization.}
Recorded poses provide an initial rig trajectory, but pose errors can limit reconstruction quality even with per-image refinement (\cref{sec:audit,sec:poses}).
Where odometry-based initialization is used, we estimate rig motion from training lidar sweeps with KISS-ICP~\cite{vizzo2023kissicp} before joint scene--rig refinement.
However, odometry reliability varies with vehicle motion, lidar configuration, and sampling.
We therefore adapt initialization to these conditions, keeping reliable recorded pose components where the lidar estimates drift or are unstable.

Let $\mathbf{T}^{\mathrm{rec}}_{Ws}(t)$ denote the recorded sensor-to-world poses and $\overline{\mathbf{T}}_{Wr}(\tau_k)$ the initialized reference-lidar poses.
The initialization correction and the resulting sensor poses are
\begin{equation}
\mathbf{E}^{0}_{k}=\overline{\mathbf{T}}_{Wr}(\tau_k)\bigl(\mathbf{T}^{\mathrm{rec}}_{Wr}(\tau_k)\bigr)^{-1},\quad
\overline{\mathbf{T}}_{Ws}(t)=\mathbf{E}^{0}(t)\,\mathbf{T}^{\mathrm{rec}}_{Ws}(t).
\label{eq:rig-initialization}
\end{equation}
The correction acts as in \cref{eq:rig-action}, with center $\mathbf{c}^{0}(t)$ the recorded reference-lidar position and displacement $\mathbf{d}^{0}(t)$ the offset to the initialized one.
Both are interpolated linearly between training timestamps, while the correction rotation $\mathbf{Q}^{0}(t)$ is interpolated by slerp.
At each timestamp, the same initialization correction acts on all sensor poses and actor boxes.
For recorded poses, $\mathbf{E}^{0}(t)=\mathbf{I}$.

On nuScenes, our initialization pipeline adds tilt anchoring to recorded gravity, backward-odometry warm-up, temporal smoothing, and lidar bundle adjustment~\cite{liu2021balm,liu2023balm2} for trajectory consistency.
Details are in \cref{sec:suppl_recipes,sec:suppl_warmup,sec:suppl_ba}.

\paragraph{Interpolation to sensor timestamps.}
Denote the rig pose correction at $\tau_k$ as $\Delta_k=(\mathbf{Q}_k,\mathbf{d}_k)$, and let $\mathcal{D}=\{\Delta_k\}_{k=1}^{K}$.
Each correction has six parameters in world coordinates, $\mathbf{d}_k$ and a rotation vector $\boldsymbol{\omega}_k$ with $\mathbf{Q}_k=\exp([\boldsymbol{\omega}_k]_\times)$, and is interpolated linearly between training timestamps and held constant beyond them.
Every camera image, lidar sweep, radar scan and held-out frame is corrected at its own time\-stamp.
No held-out observation shapes the corrections.

\paragraph{Joint camera--lidar fitting.}
Let $\mathcal{T}_{C}$ and $\mathcal{T}_{L}$ index the training images
and lidar sweeps, with observations $I_{s,t}$ and $Y_{s,t}$.
The camera and lidar rolling-shutter models use each training frame's linear and angular velocity, to which we learn a correction $\mathcal{V}$.
We jointly optimize the scene parameters and the rig pose, extrinsic and velocity corrections:
\begin{equation*}
\begin{aligned}
\min_{\Theta,\mathcal{D},\mathcal{M},\mathcal{V}}\quad
&\sum_{(s,t)\in\mathcal{T}_{C}}
\mathcal{L}_{C}\!\left(
\mathcal{R}_{C}(\Theta,\mathcal{P}_{s,t},\mathcal{V},t), I_{s,t}
\right)
\\
&+\sum_{(s,t)\in\mathcal{T}_{L}}
\mathcal{L}_{L}\!\left(
\mathcal{R}_{L}(\Theta,\mathcal{P}_{s,t},\mathcal{V},t), Y_{s,t}
\right)
+\mathcal{L}_{\mathrm{reg}}.
\end{aligned}
\end{equation*}

Here $\mathcal{R}_{C}$ and $\mathcal{R}_{L}$ are the camera and lidar renderers, with losses $\mathcal{L}_{C}$ and $\mathcal{L}_{L}$ (\cref{sec:suppl_impl}).
The regularizer $\mathcal{L}_{\mathrm{reg}}$ combines opacity and scale terms, norm penalties on the rig pose and velocity corrections, and actor smoothness.

\subsection{Radar Rendering}
\label{sec:sensors}

\begin{figure}[!ht]
\centering
\includegraphics[width=\linewidth]{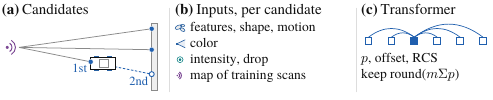}\vspace{-4pt}
\caption{\textbf{Radar decoder}, fitted with the scene and poses frozen.}\vspace{-4pt}
\label{fig:radar}
\end{figure}

Sparse, noisy radar detections provide weak supervision for dense geometry, while ray intersections require stable surfaces, so we fit only a radar decoder (\cref{fig:radar}) to the training scans, with the camera--lidar scene and poses fixed (\cref{sec:suppl_radar} tests a scene trained with radar).
As in NeuRadar~\cite{rafidashti2025neuradar}, a transformer reads a scan's candidates jointly, since a radar reports a few detections per object, not one per ray, and gives each a detection probability $p$.
Second surfaces capture radar passing under and around cars, and a scan reports $\mathrm{round}(m\sum p)$ detections, with a count scale $m$ that is 1 in training and 1.375 for scoring on every dataset, set once by F1 on the 18 nuScenes validation scenes (\cref{sec:suppl_radar}).

%% file: sec/5_experiments.tex
\section{Experiments}
\label{sec:experiments}

\begin{table*}[t]
\centering
\footnotesize
\setlength{\tabcolsep}{4pt}
\renewcommand{\arraystretch}{0.96}
\setlength{\aboverulesep}{0.2ex}
\setlength{\belowrulesep}{0.35ex}

\newcommand{\rsbest}[1]{\cellcolor{black!18}\textbf{#1}}
\newcommand{\rssecond}[1]{\cellcolor{black!7}#1}

\begin{tabular*}{\textwidth}{@{\extracolsep{\fill}}l ccc ccc ccc@{}}
\toprule
& \multicolumn{3}{c}{\textbf{PandaSet}}
& \multicolumn{3}{c}{\textbf{Argoverse 2}}
& \multicolumn{3}{c}{\textbf{nuScenes}} \\
\cmidrule(lr){2-4}\cmidrule(lr){5-7}\cmidrule(lr){8-10}
Method
& PSNR$\uparrow$ & SSIM$\uparrow$ & LPIPS$\downarrow$
& PSNR$\uparrow$ & SSIM$\uparrow$ & LPIPS$\downarrow$
& PSNR$\uparrow$ & SSIM$\uparrow$ & LPIPS$\downarrow$ \\
\midrule
NeuRAD \cite{tonderski2024neurad}
& 25.80 & 0.753 & 0.250
& 26.18 & 0.721 & 0.310
& 26.17 & 0.790 & 0.312 \\
Street Gaussians \cite{yan2024streetgaussians}
& 24.73 & 0.745 & 0.314
& 25.52 & 0.754 & 0.374
& 25.54 & 0.799 & 0.375 \\
OmniRe \cite{chen2025omnire}
& 24.71 & 0.745 & 0.315
& 25.61 & 0.753 & 0.375
& 25.50 & 0.798 & 0.386 \\
SplatAD \cite{hess2025splatad}
& 26.76 & 0.815 & 0.193
& 28.42 & 0.826 & 0.270
& 27.54 & 0.849 & 0.302 \\
LiHi-GS \cite{kung2025lihigs}
& 26.84 & 0.827 & \rssecond{0.179}
& -- & -- & --
& 27.60 & 0.845 & 0.283 \\
IDSplat \cite{lindstrom2026idsplat}
& 26.78 & 0.814 & \rsbest{0.174}
& -- & -- & --
& -- & -- & -- \\
XSIM \cite{patakin2026xsim}
& 27.00 & 0.806 & 0.194
& 29.44 & 0.842 & 0.251
& -- & -- & -- \\
SimULi \cite{turki2026simuli}
& 27.12 & 0.830 & 0.220
& -- & -- & --
& -- & -- & -- \\
\midrule
SplatAD (reprod., exact)
& 26.79 & 0.816 & 0.202
& 28.66 & 0.829 & 0.270
& 27.64 & 0.850 & 0.307 \\
SplatAD (reprod.)
& 27.08 & 0.820 & 0.198
& 29.15 & 0.833 & 0.265
& 28.31 & 0.856 & 0.302 \\
SplatAD+$^\diamond$
& \rssecond{27.61} & \rssecond{0.834} & 0.187
& \rssecond{29.89} & \rssecond{0.850} & \rssecond{0.243}
& \rssecond{29.63} & \rssecond{0.882} & \rssecond{0.256} \\
\textbf{\name}$^\diamond$
& \rsbest{27.78} & \rsbest{0.838} & \rssecond{0.179}
& \rsbest{30.48} & \rsbest{0.861} & \rsbest{0.227}
& \rsbest{31.86} & \rsbest{0.911} & \rsbest{0.204} \\
\midrule
$\Delta$PSNR / wins vs SplatAD+
& \multicolumn{3}{c}{\textbf{+0.17} [0.13, 0.22], 10/10}
& \multicolumn{3}{c}{\textbf{+0.59} [0.35, 0.90], 10/10}
& \multicolumn{3}{c}{\textbf{+2.22} [1.73, 2.71], 10/10} \\
$\Delta$PSNR / wins vs SplatAD (reprod.)
& \multicolumn{3}{c}{\textbf{+0.70} [0.58, 0.85], 10/10}
& \multicolumn{3}{c}{\textbf{+1.33} [0.83, 1.95], 10/10}
& \multicolumn{3}{c}{\textbf{+3.55} [2.99, 4.11], 10/10} \\
\bottomrule
\end{tabular*}

\caption{\textbf{Held-out camera frames on the SplatAD benchmark.}
\name is best on every metric but PandaSet LPIPS, and its PSNR beats SplatAD+'s on all 30 scenes (bottom rows).
Against SplatAD+, it also lowers FID, which needs no aligned pixels, by 2.6, 1.4 and 10.9 on PandaSet, Argoverse~2 and nuScenes.
Published NeuRAD, Street Gaussians, OmniRe and SplatAD results are from SplatAD's Table~1; LiHi-GS results are from its project page, which reports no Argoverse~2 results.
IDSplat, which needs no human annotations, SimULi and XSIM report their own runs on SplatAD's scenes, with the protocol differences of \cref{sec:suppl_benchmark}.
SplatAD (reprod., exact) uses the official code and paper settings; SplatAD (reprod.) adds the learning-rate decay of \cref{sec:suppl_impl}, and SplatAD+ adds per-image pose refinement.
$^\diamond$Held-out frames rendered with learned pose corrections interpolated to their times (\cref{sec:setup}); SplatAD (reprod.) learns none; SplatAD's Table~1 and SplatAD on the unseen scenes of \cref{tab:poses} use uncorrected poses.
Dark/light gray: best/second-best distinct values per metric, ties included.
Bottom rows: mean PSNR gains (dB) over SplatAD+ and over SplatAD (reprod.), with 95\% confidence intervals and scene wins.}\vspace{-4pt}
\label{tab:d1}
\end{table*}

\begin{figure*}[t]
\centering
\includegraphics[width=\linewidth]{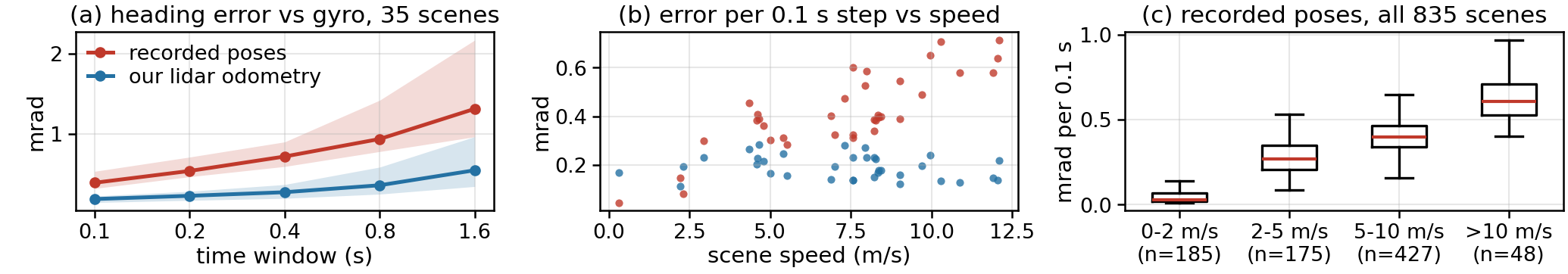}\vspace{-4pt}
\caption{\textbf{nuScenes' recorded poses against the car's gyro.} (a) Heading error accumulated over 0.1--1.6\,s on
35 nuScenes scenes: median over scenes, interquartile band; recorded poses (red) and our train-only
lidar odometry (blue). (b) Each scene's error per 0.1\,s step against its speed. (c) The recorded poses' error per
step on all 835 nuScenes scenes with CAN bus data, by speed.}\vspace{-4pt}
\label{fig:gyro}
\end{figure*}

\subsection{Setup}
\label{sec:setup}

\paragraph{Scene sets.}
We compare methods on the \emph{SplatAD benchmark}, the 30 scenes SplatAD reports on \cite{hess2025splatad}: 10 each from PandaSet, Argoverse~2 and nuScenes, with its crops and splits.
Four more sets extend the comparison: 10 \emph{hard nuScenes} scenes selected for noisy poses and fast motion, 18 \emph{nuScenes validation} scenes (five also in the benchmark or hard sets, under another split), 10 \emph{Waymo} scenes and 10 highway scenes of MAN TruckScenes \cite{fent2024truckscenes}.
Pose tests add 10 nuScenes \emph{development} scenes, used to develop the pose pipeline, and 16 \emph{unseen} dry daytime scenes, picked to cover median speeds of 4 to 12\,m/s evenly (one is also hard).

\paragraph{Protocol and metrics.}
Every other frame of every sensor is held out from training, radar scans included; on the validation scenes, the 2\,Hz keyframes of the cameras and lidar are held out instead, so that the detectors and planner of \cref{tab:detectors,tab:planner} run on them.
No step before training, from the odometry to track completion, reads held-out data, except box fitting and the radar mount check in a few tests, in both runs compared (\cref{tab:runsets}).
As a simulator would, we render each held-out frame with the pose correction interpolated to its time (\cref{sec:rig-refinement}), for every method that learns one; standard evaluation uses uncorrected poses, penalizing any method whose correction moved the scene.
The interpolation reads no held-out data, but it moves the held-out cameras, so a lead over a method with no correction mixes better poses with a better scene (\cref{tab:gains}).
Each scene trains for 30k steps on one H100 GPU.
We score held-out camera frames with PSNR, SSIM \cite{wang2004ssim}, LPIPS \cite{zhang2018lpips} and FID \cite{heusel2017fid} (confirmed by FD-DINOv2 \cite{stein2023fddinov2}), lidar with SplatAD's metrics, and radar with the F1 of rendered detections matched to measured ones (\cref{sec:suppl_radar}).
We compare two methods on the same scenes by the mean difference and the scenes won; the tables and supplement add a bootstrap 95\% confidence interval \cite{efron1993bootstrap} and a Wilcoxon signed-rank $p$-value \cite{wilcoxon1945}.

\paragraph{Baselines.}
Our baseline is SplatAD+, the official SplatAD implementation with per-image pose refinement enabled and corrections interpolated to held-out times.
SplatAD (reprod.) is SplatAD+ without learned pose corrections, to show what per-image refinement adds; renders use its learned rolling-shutter velocities.
In \cref{tab:d1} and the other final-run results (\cref{tab:runsets}), both use our learning-rate decay, which lifts SplatAD by 0.29 to 0.67\dB (\cref{sec:suppl_impl}).
SplatAD (reprod., exact) omits it.
To test whether our poses also help a neural field, we train NeuRAD \cite{tonderski2024neurad} with its paper settings (20{,}000 steps, no pose optimizer) on the hard and unseen nuScenes, Waymo and validation scenes (\cref{sec:poses}).
Baselines use recorded poses, and \name uses the poses of \cref{sec:rig-refinement}; pose tests that change the poses or the rendering say so (\cref{tab:poses}; \cref{tab:poses_full,tab:gains,sec:suppl_ba}).

\input{sec/3_audit}

\subsection{Comparison with Prior Work}
\label{sec:prior}

\paragraph{SplatAD benchmark.}
\name improves held-out camera PSNR over SplatAD+ on all 30 benchmark scenes, by 0.17, 0.59 and 2.22\dB on PandaSet, Argoverse~2 and nuScenes (\cref{tab:d1}), and by 0.23, 0.49 and 2.17\dB with every method's held-out poses fitted to its frozen scene.
Most of its lead over SplatAD (reprod.) comes from better poses (\cref{sec:poses,tab:gains}), so it is largest on nuScenes, whose recorded poses are worst (\cref{sec:audit}).
Without learned pose corrections, \name still beats every published PSNR on PandaSet and nuScenes, but not XSIM's on Argoverse~2 (\cref{tab:gains}).
The nuScenes lead is not only the poses: when both train on the same bundle-adjusted poses without the learning-rate decay, SplatAD gains 1.94\dB from them, and the unregularized \name of \cref{sec:poses} still beats it by 1.01\dB on all 10 scenes (\cref{sec:suppl_ba}).
\name also matches or beats SplatAD (reprod.) on every lidar metric (\cref{tab:lidar}).

\paragraph{Additional scenes and datasets.} \name has the highest PSNR on each of the hard nuScenes, nuScenes validation, Waymo and TruckScenes sets (\cref{tab:main}).
On both nuScenes sets it improves every scene over SplatAD (reprod.) and SplatAD+, with mean gains of 2.05 and 2.47\dB over the better of the two, and beats NeuRAD by 5.09 and 4.71\dB.
On Waymo it gains 0.10\dB over SplatAD+ (9 of 10 scenes) and 1.79\dB over NeuRAD, although NeuRAD has better LPIPS.
On TruckScenes it gains 2.68\dB over SplatAD+, on all 10 scenes.

\subsection{Ablations and Analysis}
\label{sec:poses}

\begin{table}[t]
\centering
\footnotesize
\setlength{\tabcolsep}{2.5pt}
\renewcommand{\arraystretch}{1.0}
\setlength{\aboverulesep}{0.2ex}
\setlength{\belowrulesep}{0.35ex}

\begin{tabular*}{\linewidth}{@{\extracolsep{\fill}}lrcc@{}}
\toprule
Comparison & $\Delta$ PSNR & 95\% CI & Wins \\
\midrule
\rowcolor{black!7}
\multicolumn{4}{@{}l@{}}{%
    \textbf{\name on the SplatAD benchmark}} \\
Rig vs per-image refinement
& $+0.32$ & [$+0.23$, $+0.44$] & 30/30 \\
Rig refinement vs none
& $+1.07$ & [$+0.86$, $+1.29$] & 30/30 \\
Whole pose pipeline vs none
& $+1.52$ & [$+1.10$, $+1.99$] & 30/30 \\
\midrule
\rowcolor{black!7}
\multicolumn{4}{@{}l@{}}{%
    \textbf{Unseen nuScenes: odometry vs recorded}} \\
SplatAD
& $+0.95$ & [$+0.50$, $+1.46$] & 14/16 \\
NeuRAD
& $+0.80$ & [$+0.32$, $+1.38$] & 12/16 \\
\name
& $+2.19$ & [$+0.96$, $+3.66$] & 14/16 \\
\quad the 11 that train normally
& $+0.83$ & [$+0.38$, $+1.29$] & 9/11 \\
\midrule
\rowcolor{black!7}
\multicolumn{4}{@{}l@{}}{%
    \textbf{Hard nuScenes: anchored vs recorded}} \\
\name
& $+0.33$ & [$-0.04$, $+0.84$] & 6/10 \\
\midrule
\rowcolor{black!7}
\multicolumn{4}{@{}l@{}}{%
    \textbf{MOISST++'s sequences}} \\
\name vs MOISST++, Splatfacto
& $-0.66$ & [$-1.14$, $-0.22$] & 2/15 \\
All-Frame vs MOISST++, SplatAD
& $+0.58$ & [$+0.21$, $+0.97$] & 10/15 \\
\bottomrule
\end{tabular*}

\caption{\textbf{Pose tests.}
Every comparison favors rig refinement or our poses except the one scored by MOISST++'s benchmark renderer, Splatfacto; only the hard-scene interval includes zero.
Each row compares two settings on the same scenes: mean held-out PSNR difference (first minus second, dB), 95\% confidence interval and scenes won/total.
Odometry: train-only lidar odometry; anchored: with tilt anchoring; recorded: the dataset's poses; All-Frame: \name All-Frame, trained on every frame.
Both settings use per-image refinement for SplatAD and \name on the unseen scenes and rig refinement for \name on the hard scenes; NeuRAD uses none.
The benchmark rows use the training recipe of \cref{tab:d1}; the unseen and hard tests use the base recipe of \cref{tab:runsets}.}\vspace{-4pt}
\label{tab:poses}
\end{table}

\paragraph{Sharing one correction.}
Rig refinement beats per-image refinement on all 30 benchmark scenes, by 0.32\dB on \name's poses (\cref{tab:poses}), but not measurably on Waymo ($+0.06$\dB; \cref{tab:poses_full}).
Giving each sensor its own correction, interpolated to its capture times, instead loses 0.56\dB and is worse on all 30 scenes (\cref{tab:ablations}).
Bundle adjustment adds a further 0.46\dB on 19 of the 20 benchmark and hard nuScenes scenes (\cref{sec:suppl_ba}), so part of \cref{tab:d1}'s nuScenes lead comes from the poses.
Per-image refinement recovers only part of the gain of better poses: in SplatAD on the 26 development and unseen scenes, refinement alone reaches 39\% of the gain of odometry poses with refinement, falling 0.98\dB short (\cref{tab:poses_full}).

\paragraph{Cross-framework generalization.}
Rig refinement also benefits SplatAD and NeuRAD when fitted within each framework (\cref{tab:framework_refinement}).
In SplatAD on recorded poses, it beats per-image refinement by 0.13, 0.45 and 0.41\dB on PandaSet, Argoverse~2 and nuScenes (8, 10 and 9 of 10 scenes).
\paragraph{Against MOISST++.}
\name's poses beat MOISST++'s released poses by 0.58\dB on 15 sequences of its benchmark \cite{herau2026moisstpp} (10 of 15; \cref{tab:poses}), though on nuScenes the two are on par ($-0.07$\dB).
With the benchmark's own renderer, Splatfacto \cite{tancik2023nerfstudio}, MOISST++'s poses score 0.52\dB higher than \name All-Frame's and 0.66\dB higher than those \name learns with every other frame held out.
Splatfacto ignores the rolling shutter, which MOISST++'s poses absorb by moving Waymo's side and corner cameras up to 29\,cm along their viewing axes (\name: at most 2.6\,cm; \cref{sec:suppl_moisst}).

\paragraph{Mountings as a calibration.}
The learned camera mountings recur on new scenes: on 16 PandaSet scenes outside the benchmark, they lie 2.82\mrad nearer the mean of the benchmark scenes' learned mountings than the dataset's calibration does (16 of 16; \cref{sec:suppl_calib}).
They also transfer: given the mean mountings from four other scenes, SplatAD (reprod.) gains 0.38\dB on the 10 benchmark scenes (10 of 10).
In simulation, with known ground truth, rig refinement, initialized by lidar bundle adjustment and multi-view photometric consensus, removes 90--91\% of mounting rotation error and 95--96\% of frame-to-frame drift, beating per-image refinement on all 6 CARLA~\cite{dosovitskiy2017carla} scenes (\cref{sec:suppl_perturb}).

\paragraph{Scene-model components.}
Foreground-detached sky compositing, regularized temporal appearance and capture-time actor tracks (\cref{sec:suppl_impl}) together raise held-out PSNR over the unregularized model by 0.22, 0.16 and 0.26\dB on PandaSet, Argoverse~2 and nuScenes (27 of 30 scenes; \cref{sec:suppl_ablations}).
Track completion raises PSNR on the road users it restores by 0.97\dB (better in 9 of the 16 scenes where it restores any) and leaves whole frames unchanged ($+0.02$\dB; \cref{tab:tracks,sec:suppl_tracks}).

\subsection{Sensor Simulation and Downstream Use}
\label{sec:sim}

\begin{figure*}[t]
\centering
\includegraphics[width=0.96\linewidth]{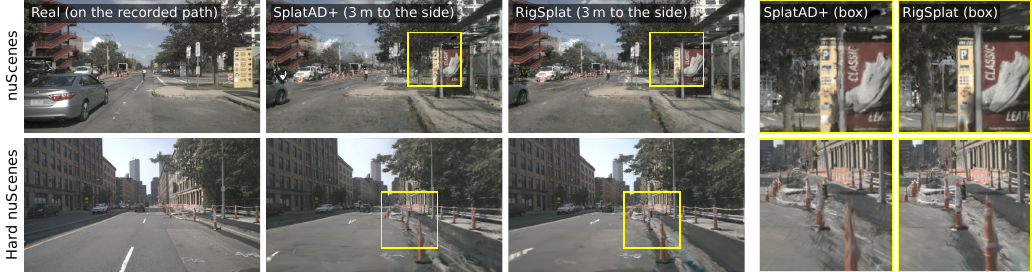}\vspace{-6pt}
\caption{\textbf{Renders 3\,m to the side of the recorded path} on the median-gain nuScenes and hard nuScenes scenes (\cref{tab:shift}).}\vspace{-6pt}
\label{fig:qual_shift_main}
\end{figure*}

\paragraph{Novel viewpoints.}
\name has lower FID than SplatAD+ at every offset on each dataset (\cref{fig:qual_shift_main,tab:shift}).
We use FID because no real image exists at these viewpoints: 2 or 3\,m to the side of the recorded path, about one lane, or 1\,m above it.
In simulation, where these offsets have ground truth, rig refinement beats per-image refinement by 0.69--0.82\dB under pose and mounting error, and FID ranks rig refinement, per-image refinement and no correction as PSNR does.
At 3\,m, \name lowers FID from SplatAD+'s 42.5, 33.6 and 44.8 to 39.4, 31.5 and 33.3 on PandaSet, Argoverse~2 and nuScenes and wins on 8 to 10 of the 10 scenes of each set and on all 18 validation scenes.
Rig refinement alone also lowers FID at 3\,m against per-image refinement, by 2.96 on average and on 28 of the 30 benchmark scenes, when both refine the same odometry poses (\cref{sec:suppl_offpath_pose}).

\paragraph{Radar.}
\label{sec:radar}
\name's radar beats pseudo-radar, which reports the usual number of detections per scan at random rendered surfaces, by 0.241 F1 on all 20 benchmark and hard nuScenes scenes (\cref{sec:suppl_radar}).
Against NeuRadar \cite{rafidashti2025neuradar}, trained with its released code on our split of the hard scenes, it is on par in F1 (0.575 vs.\ 0.554, better on 5 of 10 scenes): NeuRadar tends to find more real detections within 50\,m, while \name finds more at 50--100\,m and is more precise beyond 100\,m, on every scene.
With half-precision attention, it also renders each scan faster than NeuRadar in mixed precision, 14.5 vs.\ 17.7\,ms, on all 10 scenes.

\begin{table}[t]
\centering
\footnotesize
\setlength{\tabcolsep}{2.5pt}
\renewcommand{\arraystretch}{1.0}
\setlength{\aboverulesep}{0.2ex}
\setlength{\belowrulesep}{0.35ex}

\newcommand{\rsbest}[1]{\cellcolor{black!18}#1}
\newcommand{\rsbig}[1]{\cellcolor{black!18}\textbf{#1}}
\newcommand{\realnds}[1]{\textcolor{black!60}{\textit{real NDS} \underline{\textbf{#1}}}}

\begin{tabular*}{\linewidth}{@{\extracolsep{\fill}}l*{6}{c}@{}}
\toprule
NDS$\uparrow$ & \multicolumn{3}{c}{Within 30\,m} & \multicolumn{3}{c}{Beyond 30\,m} \\
\cmidrule(lr){2-4}\cmidrule(l){5-7}
Renderer & Path & 2\,m & 4\,m & Path & 2\,m & 4\,m \\
\midrule
\rowcolor{black!7}
\textbf{RayDN \cite{liu2024raydn}} \textit{(C)} & \multicolumn{3}{c}{\realnds{69.7}} & \multicolumn{3}{c}{\realnds{43.6}} \\
SplatAD (reprod.) & 63.8 & 60.6 & 53.6 & 39.3 & 37.5 & 34.7 \\
SplatAD+ & 66.6 & 63.4 & 56.4 & \rsbest{43.0} & 39.9 & 36.6 \\
\textbf{\name} & \rsbest{67.8} & \rsbest{66.9} & \rsbest{61.3} & 42.3 & \rsbest{41.9} & \rsbest{38.3} \\
\midrule
\rowcolor{black!7}
\textbf{LION-Mamba \cite{liu2024lion}} \textit{(L)} & \multicolumn{3}{c}{\realnds{76.2}} & \multicolumn{3}{c}{\realnds{59.4}} \\
SplatAD (reprod.) & 50.0 & 46.8 & 42.6 & 34.7 & 32.2 & 30.0 \\
SplatAD+ & 53.4 & 49.3 & 45.0 & 37.5 & 36.4 & 33.5 \\
\textbf{\name} & \rsbig{61.2} & \rsbig{58.6} & \rsbig{53.7} & \rsbig{43.2} & \rsbest{40.0} & \rsbest{35.7} \\
\midrule
\rowcolor{black!7}
\textbf{MV2DFusion \cite{wang2026mv2dfusion}} \textit{(C+L)} & \multicolumn{3}{c}{\realnds{78.6}} & \multicolumn{3}{c}{\realnds{63.1}} \\
SplatAD (reprod.) & 65.0 & 62.6 & 57.1 & 47.3 & 45.4 & 42.3 \\
SplatAD+ & 69.7 & 64.6 & 59.9 & 51.7 & 48.8 & 45.5 \\
\textbf{\name} & \rsbest{74.5} & \rsbig{72.2} & \rsbig{68.1} & \rsbest{55.8} & \rsbest{53.6} & \rsbest{49.9} \\
\midrule
\rowcolor{black!7}
\textbf{LiRaFusion \cite{song2024lirafusion}} \textit{(L+R)} & \multicolumn{3}{c}{\realnds{70.6}} & \multicolumn{3}{c}{\realnds{52.3}} \\
\textbf{\name} & 61.8 & 59.0 & 54.1 & 40.3 & 38.7 & 35.7 \\
\midrule
\rowcolor{black!7}
\textbf{RaCFormer \cite{chu2025racformer}} \textit{(C+R)} & \multicolumn{3}{c}{\realnds{68.0}} & \multicolumn{3}{c}{\realnds{49.0}} \\
\textbf{\name} & 61.9 & 60.7 & 55.3 & 41.1 & 39.8 & 37.3 \\
\midrule
\multicolumn{7}{@{}l@{}}{\scriptsize C: Camera; L: Lidar; R: Radar} \\
\bottomrule
\end{tabular*}

\caption{\textbf{3D detection by object distance.}
NDS of released detectors on held-out frames of the 18 nuScenes validation scenes, for objects within and beyond 30\,m of the recorded ego vehicle.
Underlined gray: each detector's NDS on the real recordings; shifted views use the on-path value.
Path: the recorded path; 2\,m and 4\,m: lateral shifts, averaging left and right.
Dark gray marks the best renderer; bold marks \name's values more than 5 NDS points above the better of SplatAD (reprod.) and SplatAD+ at each detector, viewpoint and distance group.
SplatAD renders no radar.}\vspace{-4pt}
\label{tab:detectors}
\end{table}

\paragraph{Downstream perception.}
Without fine-tuning, five released nuScenes detectors spanning camera, lidar and radar score higher on \name's renders than on SplatAD's in 17 of the 18 detector, viewpoint and distance settings with a SplatAD comparison; the camera detector on path beyond 30\,m is 0.7 NDS behind SplatAD+ (\cref{tab:detectors}).
In our main setting, within 30\,m, where nuScenes evaluates all ten classes \cite{caesar2020nuscenes} and a driving system must react first, \name beats the better of SplatAD (reprod.) and SplatAD+ with each of the three detectors that use no radar and at every viewpoint, by 1.2--4.9 NDS for the camera detector and 4.8--9.3 for the two that use lidar.
On path, the camera--lidar detector keeps 95\% of its real NDS with \name, vs.\ 89\% with SplatAD+, and radar-fusion detectors LiRaFusion \cite{song2024lirafusion} and RaCFormer \cite{chu2025racformer} keep 88\% and 91\%.

\paragraph{Editing, planning and speed.}
\label{sec:editing_results}
Mask R-CNN \cite{he2017maskrcnn} still finds most vehicles in \name's renders after a 2\,m move (\cref{sec:suppl_sim}), and UniAD's \cite{hu2023uniad} plans on them are 0.64\,m on average from its plans on the real frames at 3\,s, with no more collisions (\cref{tab:planner}).
\name renders 49--77 camera frames/s on one H100, 5--9\% slower than SplatAD and 7--10$\times$ faster than NeuRAD.

%% file: sec/3_audit.tex
\subsection{Pose Accuracy in Driving Datasets}
\label{sec:audit}
\label{sec:pose-errors}

We first test the recorded vehicle poses without fitting any scene: with lidar on PandaSet, Argoverse~2, Waymo \cite{sun2020waymo}, and nuScenes, and with the car's gyroscope on nuScenes.

\paragraph{Lidar alignment.}
Exact poses would make two lidar sweeps line up in the world frame.
For sweeps at frames $f$ and $f+g$, we remove moving road users, place the remaining returns with the recorded poses, and estimate the residual alignment correction by trimmed point-to-plane ICP \cite{besl1992icp,chen1992object} along geometrically observable directions, checking registration noise via direct vs.\ chained alignments.
nuScenes needs the largest corrections: the median over scenes of each scene's median correction between consecutive sweeps is 0.93 to 1.91\mrad on three 10-scene nuScenes sets, against 0.29--0.51\mrad on 10 scenes of each other dataset.

\paragraph{Gyroscope check.}
nuScenes records the car's gyroscope at 100\,Hz on its CAN bus; neither this measure nor our odometry uses it.
Over the 835 scenes with CAN data, the recorded poses' heading changes differ from the gyroscope's integrated turns by a median $0.34$\mrad per $0.1$\,s, across cities and conditions (\cref{fig:gyro}).
Lidar odometry on the training sweeps (\cref{sec:rig-refinement}) agrees with the gyroscope better than the recorded poses on 34 of 35 benchmark, hard, and unseen nuScenes scenes over $1.6$\,s (33 of 35 over $0.1$\,s), cutting the median $1.6$\,s disagreement from $1.31$ to $0.55$\mrad.

\paragraph{Held-out lidar.}
Odometry also places held-out lidar sweeps more consistently, scored by the median point-to-plane distance to sweeps 2.5\,s apart with moving road users masked.
With tilt anchored to recorded gravity (\cref{sec:rig-refinement}), it lowers this distance from 11.03\,cm to 7.48\,cm on the same 35 scenes, below the recorded poses on all 35.
Bundle-adjusting the training-sweep poses to the training lidar lowers it by a further 1.90\,cm on average on the 20 benchmark and hard scenes; \name's learned rig correction leaves it unchanged, but lowers it by 1.24\,cm on all 20 when trained from the unadjusted poses (\cref{tab:heldout_lidar}).

Odometry poses also render better: on the 16 unseen nuScenes scenes, they raise held-out PSNR over the recorded poses by 0.95\dB for SplatAD, with per-image refinement on both, and by 0.80\dB for NeuRAD (\cref{tab:poses}).

%% file: sec/6_limitations.tex
\section{Limitations}
\label{sec:limitations}

We chose the pose pipeline's steps per dataset by hand: tilt anchoring and keeping the recorded tilt and height were picked on benchmark scenes (\cref{sec:suppl_recipes}), and bundle adjustment, used on nuScenes only, was screened on scenes that overlap its PSNR tests (\cref{sec:suppl_ba}).
The pipeline helps most where recorded poses are poor and is neutral on Waymo's accurate ones (within 0.1\dB); on the unseen scenes, odometry poses help every method we test, and \name gains 0.83\dB even without the five drives where SplatAD's paper settings fail on the recorded poses (\cref{tab:poses}; \cref{tab:poses_full}).
On the hard nuScenes scenes, the anchored poses' 0.33\dB gain over the recorded ones is within noise and NeuRAD loses 0.55\dB with them (\cref{tab:poses_full,sec:poses}).
Track completion is limited by the sparse returns of distant road users in dense traffic, and the rigid-rig model ignores fast vibration.

Without ground-truth poses on real drives, held-out gains are indirect evidence of pose accuracy, but rig refinement with the datasets' mountings recovers known rotation errors added to PandaSet and Waymo drives better than per-image refinement (19 of 20 drives); its learned mountings, which depart from those calibrations, are so far corroborated on PandaSet (\cref{sec:suppl_calib,sec:suppl_perturb,sec:suppl_norender}).
DenoiseGS \cite{linghu2026denoisegs}, NuRec \cite{nvidia2026nurec}, Instant NuRec \cite{nvidia2026instantnurec} and world models have no published results on the SplatAD benchmark, and NuRec's rig calibration is contemporaneous (\cref{tab:properties}; \cref{sec:suppl_nurec}).

Radar is scored on held-out scans between training scans, so radar from new viewpoints is untested, and 0.033 of its F1 comes from an input map of the training scans' static detections (\cref{sec:suppl_radar}).
\section{Conclusion}
\label{sec:conclusion}

Vehicle poses in public driving datasets contain errors that limit reconstruction quality, and per-image refinement only partly makes up for them.
\name corrects them in a principled way: since all sensors are mounted on one rigid rig, it refines one shared rig motion and the camera and lidar mountings from training observations alone.
It improves held-out camera PSNR over the strongest baseline on all 30 SplatAD benchmark scenes, by 2.22\dB on nuScenes, whose recorded poses are worst.
Without fine-tuning, detectors that use lidar also score 2.2--9.3 NDS points higher on its renders than on SplatAD's.
Rig refinement is a drop-in replacement for per-image refinement in both 3DGS and NeRF methods, improving SplatAD and NeuRAD.

%% file: sec/7_llm_usage.tex
\section*{LLM Usage Statement}
\label{sec:llm_usage}

The authors used Cursor, an AI code editor, with Anthropic's Claude models.
In the writing, including related work and citations, it edited or refined the authors' own text, mostly condensing and reorganizing it, drafted some sentences from the authors' notes, and checked numbers and references against the result files and the cited papers.
For the code, experiments, figures, data and research ideas, the authors reviewed, edited or approved work it generated interactively: evaluation, analysis and figure code, a MOISST++ re-implementation, rule-based scene and frame lists, the tests' decision rules, training and evaluation runs, and proposed hypotheses and analyses.
Claude also gave reviewer-style feedback on drafts of the full paper.
The authors checked every claim, number and citation and take full responsibility for all submitted content.

%% file: sec/X_suppl_short.tex
\clearpage
\hypersetup{pageanchor=false}
\setcounter{page}{1}
\maketitlesupplementary
\raggedbottom
\let\footnotesize\scriptsize %
\setlength{\textfloatsep}{8pt plus 2pt minus 2pt}
\setlength{\floatsep}{5pt plus 2pt minus 1pt}
\setlength{\dbltextfloatsep}{8pt plus 2pt minus 2pt}
\captionsetup[table]{skip=3pt}
\renewcommand{\arraystretch}{0.9}
\makeatletter
\def\cvprsection{\@startsection{section}{1}{\z@}{-6pt plus -2pt minus -1pt}{3pt}{\large\bf}}
\def\cvprsubsection{\@startsection{subsection}{2}{\z@}{-3pt plus -1pt minus -1pt}{-0.6em}{\normalsize\bf}}
\renewcommand\paragraph{\@startsection{paragraph}{4}{\z@}{3pt plus 1pt minus 1pt}{-1em}{\normalfont\normalsize\bfseries}}
\setlength{\@fptop}{0pt}
\setlength{\@fpsep}{\floatsep}
\makeatother
\setcounter{section}{0}
\renewcommand{\thesection}{S\arabic{section}}
\setcounter{table}{0}
\renewcommand{\thetable}{S\arabic{table}}
\setcounter{figure}{0}
\renewcommand{\thefigure}{S\arabic{figure}}

\renewcommand{\theHsection}{supplement.\arabic{section}}
\renewcommand{\theHsubsection}{\theHsection.\arabic{subsection}}

\section{Starting poses}
\label{sec:suppl_poses}
\label{sec:suppl_audit}
Odometry, tilt anchoring and bundle adjustment each lower the held-out lidar misalignment of the poses before them (\cref{tab:heldout_lidar}).
The measure is that of \cref{sec:audit}, extended to sweeps 1 and 5\,s apart: the poses under test place each held-out sweep at its own time, and each of its returns is matched to the other sweep's nearest return within 1\,m.

\begin{table}[tb]
\centering
\footnotesize
\setlength{\tabcolsep}{4pt}
\begin{tabular}{lrrrrr}
\toprule
Poses & Scenes & 1\,s & 2.5\,s & 5\,s & Lower \\
\midrule
Recorded & 35 & 6.44 & 11.03 & 17.15 & -- \\
Odometry & 35 & 4.87 & 8.09 & 12.93 & 32/35 \\
Anchored & 35 & 4.63 & 7.48 & 12.07 & 35/35 \\
Anchored, warm-up & 20 & 4.04 & 6.75 & 9.67 & 19/20 \\
Bundle-adjusted & 20 & 2.59 & 4.43 & 7.51 & 20/20 \\
Learned rig correction & 20 & 2.61 & 4.56 & 7.62 & 20/20 \\
\bottomrule
\end{tabular}
\caption{\textbf{Held-out lidar misalignment} (cm) between nuScenes sweeps 1, 2.5 and 5\,s apart: medians per scene, then over the 35 benchmark, hard and unseen scenes or the 20 benchmark and hard ones.
Each row after Odometry adds a step: tilt anchoring, the warm-up, bundle adjustment to the training sweeps' lidar (after smoothing tilt and height) and \name's learned rig correction.
Lower: scenes where the 2.5\,s misalignment is below the recorded poses'.
At 2.5\,s, bundle adjustment lowers the misalignment by 1.90\,cm [1.54, 2.29] (differences are means of per-scene differences, not differences of the medians).
On the adjusted poses, the learned correction has no measurable effect: it lowers the misalignment by 0.005\,cm [$-0.030$, $+0.039$] and brings heading changes over 8 training sweeps 0.004\mrad [$-0.087$, $+0.116$] closer to the gyroscope's (root mean square per scene).
Trained from the unadjusted poses, it lowers the misalignment by 1.24\,cm [1.02, 1.49] on all 20 scenes, 0.67\,cm less than bundle adjustment.}
\label{tab:heldout_lidar}
\end{table}

\Cref{tab:poses_full} lists the held-out image tests of the poses before bundle adjustment, and \cref{sec:suppl_ba} those after it.
On the unseen scenes, most of \name's gain from odometry poses comes from five scenes on which SplatAD's paper settings fail to train with the recorded poses; on the other 11, \name gains 0.83\dB and SplatAD 0.65\dB.

\begin{table}[tb]
\centering
\scriptsize
\setlength{\tabcolsep}{2pt}
\begin{tabular*}{\columnwidth}{@{\extracolsep{\fill}}lccc@{}}
\toprule
Comparison & $n$ & $\Delta$ PSNR, dB [95\% CI] & Wins \\
\midrule
\multicolumn{4}{@{}l@{}}{\emph{Unseen scenes, with per-image refinement}} \\
SplatAD: odometry vs recorded & 16 & $+0.95$ [$+0.50$, $+1.46$] & 14 \\
\quad interpolated corrections & 16 & $+1.05$ [$+0.59$, $+1.57$] & 15 \\
\quad all 26 scenes, interpolated & 26 & $+0.98$ [$+0.63$, $+1.36$] & 23 \\
\quad without scene-0783, also a hard scene & 15 & $+0.99$ [$+0.50$, $+1.55$] & 13 \\
NeuRAD: odometry vs recorded & 16 & $+0.80$ [$+0.32$, $+1.38$] & 12 \\
\midrule
\multicolumn{4}{@{}l@{}}{\emph{SplatAD, all 26 scenes, interpolated corrections}} \\
Per-image refinement vs none, recorded & 26 & $+0.63$ [$+0.54$, $+0.73$] & 26 \\
Per-image refinement vs none, odometry & 26 & $+0.99$ [$+0.89$, $+1.10$] & 26 \\
\quad odometry $-$ recorded (interaction) & 26 & $+0.35$ [$+0.28$, $+0.43$] & 25 \\
Odometry and refinement vs neither & 26 & $+1.61$ [$+1.32$, $+1.91$] & 26 \\
\midrule
\multicolumn{4}{@{}l@{}}{\emph{\name, SplatAD benchmark, base recipe}} \\
Whole pose pipeline vs none & 30 & $+0.97$ [$+0.75$, $+1.22$] & 30 \\
Rig refinement vs none & 30 & $+1.01$ [$+0.86$, $+1.17$] & 30 \\
Rig vs per-image refinement & 30 & $+0.43$ [$+0.34$, $+0.52$] & 29 \\
Odometry vs recorded, rig & 30 & $-0.04$ [$-0.17$, $+0.11$] & 13 \\
Anchored vs recorded, nuScenes & 10 & $+0.64$ [$+0.38$, $+0.91$] & 10 \\
\midrule
\multicolumn{4}{@{}l@{}}{\emph{\name, unseen and hard scenes}} \\
Unseen: odometry vs recorded & 16 & $+2.19$ [$+0.96$, $+3.66$] & 14 \\
\quad the 11 that train normally & 11 & $+0.83$ [$+0.38$, $+1.29$] & 9 \\
\quad with rig refinement & 16 & $+2.35$ [$+1.18$, $+3.69$] & 15 \\
Unseen: rig vs per-image, odometry & 16 & $+0.76$ [$+0.40$, $+1.26$] & 15 \\
\quad on recorded poses & 16 & $+0.59$ [$+0.36$, $+0.84$] & 15 \\
Hard: anchored vs recorded & 10 & $+0.33$ [$-0.04$, $+0.84$] & 6 \\
\quad anchored vs plain odometry & 10 & $+0.69$ [$+0.43$, $+0.99$] & 10 \\
\midrule
\multicolumn{4}{@{}l@{}}{\emph{Where it does not help}} \\
Odometry vs recorded, rig, hard & 10 & $-0.36$ [$-0.81$, $+0.19$] & 2 \\
Odometry vs recorded, rig, Waymo & 10 & $-0.08$ [$-0.21$, $+0.04$] & 3 \\
Rig vs per-image, Waymo & 10 & $+0.06$ [$-0.07$, $+0.21$] & 6 \\
NeuRAD, anchored vs rec., hard & 10 & $-0.55$ [$-0.84$, $-0.22$] & 1 \\
\bottomrule
\end{tabular*}
\caption{\textbf{Pose tests before bundle adjustment:} the mean held-out PSNR difference over $n$ scenes [95\% CI] and the scenes won.
Unseen: the 16 unseen nuScenes scenes, picked from metadata alone; both sides of \name's test use SplatAD's per-image refinement.
26 scenes: these 16 and the 10 development scenes.
\name's benchmark rows use the base recipe of \cref{tab:runsets}; \cref{tab:poses} repeats three of them with the recipe of \cref{tab:d1}.
Over the 26 scenes, per-image refinement alone reaches 39\% [29, 53] of the gain of odometry and refinement together (ratio of mean gains, bootstrapped over scenes).}
\label{tab:poses_full}
\end{table}

\subsection{Pose initialization per dataset.}
\label{sec:suppl_recipes}
Each dataset's starting poses combine lidar odometry with the recorded poses.
The odometry is KISS-ICP~\cite{vizzo2023kissicp}, run on the training sweeps with annotated moving actors removed and rigidly aligned to the recorded trajectory; on nearly straight drives, the recorded orientations set its roll.
PandaSet's benchmark runs keep its accurate recorded poses (\cref{sec:suppl_ablations}), and Waymo and TruckScenes use the odometry as is ($-0.08$\dB on Waymo; \cref{tab:poses_full}).
On Argoverse~2, the odometry drifts in pitch on a drive where the car barely moves, so we keep the recorded tilt and height and take only heading and horizontal position from the odometry.
On nuScenes, we anchor the odometry's tilt to recorded gravity (\emph{tilt anchoring}).
We chose both steps on benchmark scenes: keeping the recorded tilt and height raises held-out PSNR by 0.15\dB on the 10 Argoverse~2 benchmark scenes (8 of 10), while on the hard nuScenes scenes, with rig refinement, the gain from tilt anchoring is within noise (\cref{tab:poses_full}).
We also smooth the correction's tilt and height with a Gaussian-weighted line fit ($\sigma=0.35$\,s) so that labeled boxes do not shake, at no cost in PSNR on the 16 unseen scenes ($+0.10$\dB [$-0.05$, $+0.25$]).

On a new dataset, three diagnostics guide these choices: jumps in the odometry at the start of a drive call for the warm-up, odometry pitch drift for tilt anchoring or the recorded tilt and height, and jittering labeled boxes for smoothing.
Held-out lidar checks can screen bundle adjustment candidates before any held-out image test (\cref{sec:audit,tab:heldout_lidar}).

\subsection{Odometry warm-up.}
\label{sec:suppl_warmup}
On nuScenes, the odometry can jump in a drive's first second because KISS-ICP starts each drive with an empty map.
The jumps imply accelerations of up to 48\,m/s$^2$, and our check for such jumps finds them on 13 nuScenes drives and none on the other datasets.
The warm-up also runs the odometry backward over the training sweeps and uses that path alone for the first 1.5\,s, blending it linearly into the forward path by 2.5\,s.
This raises PSNR in each camera's first second by 0.66\dB on the six runs with jumps and by 0.95\dB on the other 21 benchmark and validation runs, while whole drives change by only $+0.06$\dB [$-0.10$, $+0.23$].
On the four drives with jumps that were not used in its development, the gain is within noise (0.52\dB [$-0.11$, $+1.22$]).
The final nuScenes runs use it on every scene except one benchmark scene, where the odometry jumps when the warm-up is used (\cref{tab:runsets}).

\subsection{Bundle-adjusted nuScenes poses.}
\label{sec:suppl_ba}
Bundle adjustment refines the car's nuScenes trajectory, leaving the sensor mountings as recorded, so that the reference lidar's training sweeps line up with one another~\cite{liu2021balm,liu2023balm2}.
It raises \name's held-out PSNR by 0.46\dB [0.28, 0.66] on the 19 benchmark and hard scenes (16 of 19) and by 0.91\dB on the remaining hard scene and the 18 validation scenes (18 of 19).
To check that the starting poses use only the training sweeps, we recompute them by interpolating the training-sweep poses.
They match the stored poses exactly on the 19 benchmark and hard scenes and to within 0.2\mrad on the other 19.
On the adjusted poses, rig refinement still beats no learned correction by 1.07\dB (19 of 19) and SplatAD's per-image refinement by 0.29\dB (17 of 19) on the 19 benchmark and hard scenes.
In runs without the learning-rate decay, SplatAD gains 1.94\dB [1.48, 2.36] on the benchmark scenes from the adjusted poses over the recorded ones (10 of 10), and the unregularized \name of \cref{sec:poses} still beats it by 1.01\dB [0.77, 1.27] (10 of 10, two seeds per scene against SplatAD's one).
All four comparisons on the adjusted poses have $p\le0.002$ (two-sided Wilcoxon).

We chose bundle adjustment from a lidar test and the 19-scene comparison above, both on scenes of \cref{tab:d1,tab:main}; 13 of the 18 validation drives are in neither.
Before any training, the adjustment lines up held-out sweeps 2.5\,s apart 1.48\,cm better on the 32 of the 35 benchmark, hard and unseen scenes whose recomputed starting poses match exactly.
We do not count this lidar test as evidence, since it could not show that heading does not get worse and its measure rewards the thin surfaces that the adjustment optimizes.

\section{Tests of the learned corrections}
\label{sec:suppl_corrections}
Held-out gains are indirect evidence of pose accuracy, so this section tests the learned corrections more directly.

\subsection{MOISST++'s benchmark.}
\label{sec:suppl_moisst}
Scored by the benchmark's global-shutter renderer, Splatfacto, MOISST++'s released poses beat ours, mostly on Waymo, where they absorb the rolling shutter.
Scored by renderers that model the rolling shutter, the two are on par (\cref{tab:moisst}).

\begin{table*}[t]
\centering
\footnotesize
\setlength{\tabcolsep}{4pt}
\begin{tabular}{lcccc}
\toprule
Comparison & All (15) & nuScenes (5) & PandaSet (5) & Waymo (5) \\
\midrule
\multicolumn{5}{l}{\emph{Splatfacto, the benchmark's renderer}} \\
\name vs MOISST++ & $-0.66$ [$-1.14$, $-0.22$], 2 & $-0.31$ [$-0.93$, $+0.38$], 1 & $-0.11$ [$-0.24$, $+0.02$], 1 & $-1.57$ [$-2.26$, $-0.85$], 0 \\
\name All-Frame vs MOISST++ & $-0.52$ [$-1.02$, $-0.05$], 5 & $-0.05$ [$-0.59$, $+0.61$], 2 & $+0.03$ [$-0.14$, $+0.18$], 3 & $-1.53$ [$-2.26$, $-0.79$], 0 \\
Odometry vs recorded & $+0.49$ [$-0.24$, $+1.46$], 8 & $+1.68$ [$-0.31$, $+4.09$], 4 & $-0.09$ [$-0.26$, $+0.09$], 2 & $-0.13$ [$-0.57$, $+0.31$], 2 \\
\name vs odometry & $+1.62$ [$+1.06$, $+2.26$], 15 & $+2.96$ [$+1.84$, $+3.86$], 5 & $+1.12$ [$+0.82$, $+1.43$], 5 & $+0.78$ [$+0.57$, $+1.06$], 5 \\
Odometry vs MOISST++ & $-2.28$ [$-3.03$, $-1.54$], 1 & $-3.27$ [$-4.52$, $-1.45$], 1 & $-1.23$ [$-1.67$, $-0.82$], 0 & $-2.35$ [$-3.12$, $-1.58$], 0 \\
\midrule
\multicolumn{5}{l}{\emph{SplatAD (reprod.), which \name builds on}} \\
\name vs MOISST++ & $+0.25$ [$-0.18$, $+0.70$], 9 & $-0.54$ [$-0.96$, $+0.03$], 1 & $+0.09$ [$-0.23$, $+0.47$], 3 & $+1.20$ [$+0.72$, $+1.70$], 5 \\
\name All-Frame vs MOISST++ & $+0.58$ [$+0.21$, $+0.97$], 10 & $-0.07$ [$-0.31$, $+0.31$], 1 & $+0.45$ [$-0.04$, $+0.88$], 4 & $+1.37$ [$+0.97$, $+1.77$], 5 \\
\name All-Frame vs \name & $+0.33$ [$+0.19$, $+0.47$], 13 & $+0.47$ [$+0.23$, $+0.70$], 5 & $+0.36$ [$+0.19$, $+0.51$], 5 & $+0.17$ [$-0.08$, $+0.38$], 3 \\
\midrule
\multicolumn{5}{l}{\emph{NeuRAD}} \\
\name vs MOISST++ & $+0.38$ [$-0.03$, $+0.82$], 10 & $-0.22$ [$-0.65$, $+0.29$], 2 & $+0.03$ [$-0.21$, $+0.27$], 3 & $+1.32$ [$+0.79$, $+1.92$], 5 \\
\bottomrule
\end{tabular}
\caption{\textbf{PSNR differences on MOISST++'s benchmark, by renderer.} Each cell: the mean held-out PSNR difference (first minus second, in dB), its 95\% confidence interval and the sequences won.
Splatfacto renders global-shutter images, as the benchmark does; SplatAD (reprod.) and NeuRAD render the rolling shutter (\cref{sec:suppl_moisst}).
Odometry: our odometry poses; \name: the poses it learns on them; \name All-Frame: \name trained on every frame, as MOISST++ fits its own; recorded: the dataset's poses, as the benchmark prepares them.}
\label{tab:moisst}
\end{table*}

\begin{table*}[t]
\centering
\footnotesize
\setlength{\tabcolsep}{3.5pt}
\begin{tabular}{l ccc ccc cc cc}
\toprule
& \multicolumn{3}{c}{Nerfacto} & \multicolumn{3}{c}{Splatfacto} & \multicolumn{2}{c}{COLMAP} & \multicolumn{2}{c}{P2M} \\
\cmidrule(lr){2-4}\cmidrule(lr){5-7}\cmidrule(lr){8-9}\cmidrule(lr){10-11}
Poses & PSNR$\uparrow$ & SSIM$\uparrow$ & LPIPS$\downarrow$ & PSNR$\uparrow$ & SSIM$\uparrow$ & LPIPS$\downarrow$
& Reproj.$\downarrow$ & Track$\uparrow$ & Prec.$\uparrow$ & Avg.$\downarrow$ \\
\midrule
\multicolumn{11}{@{}l}{\emph{nuScenes}} \\
Recorded & 20.75 & 0.707 & 0.531 & 21.94 & 0.748 & 0.403 & 1.525 & 6.13 & 0.456 & 0.335 \\
MOISST++ & \textbf{22.27} & \textbf{0.794} & \textbf{0.374} & \textbf{26.89} & 0.860 & 0.240 & \textbf{0.945} & \textbf{8.54} & 0.736 & \textbf{0.099} \\
Odometry & 20.90 & 0.721 & 0.509 & 23.62 & 0.794 & 0.331 & 1.356 & 6.27 & 0.598 & 0.145 \\
\name & 22.06 & 0.790 & 0.389 & 26.58 & 0.858 & 0.246 & 1.029 & 7.98 & 0.736 & 0.113 \\
\name All-Frame & 22.11 & 0.792 & 0.383 & 26.83 & \textbf{0.866} & \textbf{0.239} & 0.984 & 8.07 & \textbf{0.739} & 0.112 \\
\multicolumn{11}{@{}l}{\emph{PandaSet}} \\
Recorded & 21.94 & 0.700 & 0.518 & 23.52 & 0.774 & 0.319 & 1.165 & 5.52 & 0.506 & 0.316 \\
MOISST++ & \textbf{22.66} & \textbf{0.739} & \textbf{0.453} & 24.65 & \textbf{0.818} & \textbf{0.278} & 0.948 & 5.97 & \textbf{0.539} & \textbf{0.281} \\
Odometry & 21.89 & 0.701 & 0.520 & 23.43 & 0.768 & 0.323 & 1.201 & 5.47 & 0.503 & 0.324 \\
\name & 22.58 & 0.733 & 0.463 & 24.55 & 0.812 & 0.284 & 0.954 & 6.00 & 0.526 & 0.308 \\
\name All-Frame & 22.60 & 0.735 & 0.460 & \textbf{24.68} & \textbf{0.818} & 0.280 & \textbf{0.932} & \textbf{6.01} & 0.528 & 0.310 \\
\multicolumn{11}{@{}l}{\emph{Waymo}} \\
Recorded & 23.51 & 0.774 & 0.471 & 23.47 & 0.794 & 0.408 & 1.090 & 6.25 & 0.461 & 0.437 \\
MOISST++ & \textbf{24.84} & \textbf{0.804} & \textbf{0.413} & \textbf{25.69} & \textbf{0.833} & \textbf{0.337} & 0.922 & \textbf{6.92} & \textbf{0.704} & \textbf{0.311} \\
Odometry & 23.56 & 0.774 & 0.468 & 23.34 & 0.787 & 0.411 & 1.170 & 5.99 & 0.503 & 0.381 \\
\name & 23.76 & 0.784 & 0.453 & 24.13 & 0.809 & 0.383 & 0.836 & 6.53 & 0.496 & 0.426 \\
\name All-Frame & 23.76 & 0.783 & 0.452 & 24.16 & 0.810 & 0.382 & \textbf{0.824} & 6.53 & 0.494 & 0.432 \\
\bottomrule
\end{tabular}
\caption{\textbf{All ten scores on MOISST++'s benchmark:} the mean over each dataset's five sequences, as the benchmark aggregates them.
Reprojection error in pixels, track length in images, P2M average in meters.
Bold: the best of the five pose sets.}
\label{tab:moisst_scores}
\end{table*}

\begin{table*}[t]
\centering
\footnotesize
\setlength{\tabcolsep}{4pt}
\begin{tabular}{l ccccc ccc cc}
\toprule
& \multicolumn{5}{c}{Splatfacto} & \multicolumn{3}{c}{SplatAD (reprod.)} & \multicolumn{2}{c}{NeuRAD} \\
\cmidrule(lr){2-6}\cmidrule(lr){7-9}\cmidrule(lr){10-11}
Sequence & Recorded & MOISST++ & Odometry & \name & \name All-Frame & MOISST++ & \name & \name All-Frame & MOISST++ & \name \\
\midrule
nuScenes 1 & 22.61 & \textbf{25.85} & 22.87 & 25.52 & 25.40 & \textbf{28.72} & 28.38 & 28.51 & 25.98 & \textbf{26.12} \\
nuScenes 2 & 16.43 & 22.10 & 22.22 & 23.14 & \textbf{23.34} & 24.69 & 25.17 & \textbf{25.37} & 24.01 & \textbf{24.62} \\
nuScenes 3 & 19.46 & 26.78 & 22.42 & 25.59 & \textbf{26.94} & \textbf{29.38} & 28.52 & 29.09 & \textbf{28.09} & 27.56 \\
nuScenes 4 & 28.88 & \textbf{32.05} & 27.42 & 31.19 & 31.22 & \textbf{35.89} & 34.95 & 35.53 & \textbf{32.52} & 31.63 \\
nuScenes 5 & 22.29 & \textbf{27.66} & 23.16 & 27.44 & 27.28 & \textbf{30.76} & 29.72 & 30.60 & \textbf{28.42} & 28.02 \\
PandaSet 1 & 23.20 & \textbf{24.02} & 22.94 & 23.84 & 24.00 & 27.42 & 27.38 & \textbf{27.92} & \textbf{26.26} & 26.17 \\
PandaSet 2 & 22.91 & 23.56 & 23.02 & 23.66 & \textbf{23.85} & 26.40 & 27.15 & \textbf{27.52} & 25.04 & \textbf{25.49} \\
PandaSet 3 & 23.64 & 25.07 & 23.83 & 24.97 & \textbf{25.15} & 27.11 & 27.25 & \textbf{27.79} & 25.89 & \textbf{26.03} \\
PandaSet 4 & 24.29 & \textbf{25.96} & 23.97 & 25.64 & 25.69 & \textbf{28.07} & 27.63 & 27.65 & \textbf{26.46} & 26.07 \\
PandaSet 5 & 23.53 & 24.66 & 23.38 & 24.63 & \textbf{24.73} & 26.04 & 26.07 & \textbf{26.40} & 25.21 & \textbf{25.28} \\
Waymo 1 & 23.66 & \textbf{25.65} & 22.79 & 24.08 & 24.03 & 26.72 & \textbf{28.79} & 28.53 & 26.41 & \textbf{28.17} \\
Waymo 2 & 24.30 & \textbf{28.30} & 24.98 & 25.77 & 25.67 & 30.53 & 31.99 & \textbf{32.34} & 28.85 & \textbf{29.89} \\
Waymo 3 & 27.14 & \textbf{28.33} & 27.01 & 27.73 & 27.94 & 31.51 & 31.98 & \textbf{32.42} & 29.28 & \textbf{29.87} \\
Waymo 4 & 23.33 & \textbf{24.58} & 23.37 & 23.84 & 23.81 & 26.45 & \textbf{27.20} & 27.18 & 25.94 & \textbf{26.79} \\
Waymo 5 & 18.90 & \textbf{21.60} & 18.55 & 19.21 & 19.37 & 23.76 & 25.04 & \textbf{25.35} & 24.11 & \textbf{26.44} \\
\bottomrule
\end{tabular}
\caption{\textbf{PSNR per sequence} on MOISST++'s benchmark, in dB, numbered as the benchmark numbers its sequences; pose sets as in \cref{tab:moisst}.
Bold: the best pose set under each renderer.}
\label{tab:moisst_seq}
\end{table*}

\paragraph{Benchmark.}
AVoptim~\cite{herau2026moisstpp}, MOISST++'s benchmark, trains Nerfacto and Splatfacto on every other image of five sequences per dataset, with the submitted poses fixed and global-shutter rendering.
We use it unchanged on nuScenes, PandaSet and Waymo.
We submit our odometry, solved on each sequence's training sweeps alone, and the \name set, which adds the corrections \name learns with every other frame held out.
The benchmark also triangulates COLMAP features on the fixed poses, for the reprojection error and track length, and scores the lidar against a dense mesh reconstructed from the images: P2M precision is the share of lidar points within 0.15\,m of a mesh vertex, and P2M average is their mean distance to the surface (\cref{tab:moisst_scores}).

\paragraph{Global-shutter scores.}
MOISST++~\cite{herau2026moisstpp} fits every image and sweep, the held-out ones included, and has no public refinement code.
We compare with its released poses, since our re-implementation, run on every frame as MOISST++ was, scores 1.00\dB below them with Splatfacto (higher on 1 of 15 sequences).
With Splatfacto, the \name set scores 0.66\dB below MOISST++'s poses (higher on 2 of 15 sequences), mostly on Waymo, where MOISST++ moves each side and corner camera along its viewing axis by up to 29\,cm (\name: at most 2.6\,cm).
A global-shutter camera must move this way to mimic a 44\,ms rolling-shutter readout.
On all 20 side and corner cameras of the five sequences, the shift has the sign that the readout direction predicts, and its size is 0.36 to 1.55 times that predicted from the camera's sideways speed (median 0.76); a mounting error would depend on neither.
Moving the \name set's Waymo cameras by the predicted distance, with nothing fitted, raises its Splatfacto PSNR by 1.08\dB on all five sequences and leaves it 0.49\dB [$-0.22$, $+1.09$] behind MOISST++ there, within noise.
\name All-Frame, trained on every frame like MOISST++, is on par with MOISST++'s poses on nuScenes and PandaSet but still trails them on Waymo and overall (\cref{tab:moisst}).

\paragraph{Rolling-shutter scores.}
Scored by SplatAD (reprod.), the \name set is on par with MOISST++'s poses and \name All-Frame is better (10 of 15 sequences), though this renderer, which \name builds on, may favor \name's poses.
On nuScenes, MOISST++ still leads the \name set and is on par with \name All-Frame (\cref{tab:moisst,tab:moisst_seq}).
Scored by NeuRAD~\cite{tonderski2024neurad}, which also renders the rolling shutter but is not the renderer \name builds on, the \name set is again on par with MOISST++'s poses (10 of 15), ahead on all five Waymo sequences but behind on nuScenes.
The car's gyroscope, which needs no renderer, does not separate the two: on the five nuScenes sequences, the \name set's heading changes over 16 training sweeps (1.6\,s) disagree with the gyroscope's by 0.013\mrad [$-0.228$, $+0.259$] more than MOISST++'s (root mean square per sequence; less on 3 of 5).

\subsection{Mounting corrections as a calibration.}
\label{sec:suppl_calib}
If the constant mounting corrections (\cref{eq:corrected-pose}) calibrate the rig rather than fit each scene, \name should learn the same ones on new scenes, and another method should gain from them.
On PandaSet, both hold.
We predict each camera's correction $\mathbf{p}$ as its mean learned correction on the 10 benchmark scenes (0.8 to 7.7\mrad).
On 16 other PandaSet scenes, none in MOISST++'s benchmark, the rotations $\mathbf{r}$ that \name learns lie 2.82\mrad [2.38, 3.18] nearer to $\mathbf{p}$ than to the dataset's calibration ($\lVert\mathbf{r}\rVert-\lVert\mathbf{r}-\mathbf{p}\rVert$, mean over cameras), on all 16 scenes.
Given \name's mean mountings from the four PandaSet sequences of MOISST++'s benchmark that are not SplatAD benchmark scenes, SplatAD (reprod.) gains 0.38\dB [0.31, 0.45] on all 10 benchmark scenes ($p=0.002$).
This transfer cannot rule out an error of the renderer itself: \name builds on SplatAD, so a correction for such an error would transfer too.

\subsection{Perturbation study.}
\label{sec:suppl_perturb}
When we add known errors to accurate poses, rig refinement recovers positions better than per-image refinement, and rotations too when it keeps the dataset's mountings; the mountings it learns trade rotation accuracy for PSNR.
We use the 10 PandaSet benchmark scenes and the 10 Waymo scenes of \cref{tab:main}, whose recorded poses are accurate, and add Ornstein--Uhlenbeck drift and per-sweep jitter to every pose (median frame-to-frame rotation change 1.1\mrad at 10\,Hz, close to nuScenes').
We then train rig refinement, per-image refinement and no correction, and compare each held-out camera frame's rendered pose with its true pose after one rigid transform per run.
Per-image refinement recovers the true rotations better than rig refinement, by 0.44\mrad (rig refinement lower on 4 of 20 scenes), and both leave more rotation error than no correction: rig refinement 47\% more, per-image refinement 31\%.
Rig refinement recovers position better, by 0.34\,cm, and renders 0.11\dB higher PSNR.
With the dataset's mountings kept, rig refinement recovers the true rotations better than per-image refinement, by 1.42\mrad [0.98, 1.85] (19 of 20 scenes), removing 21\% of the added rotation error.
The learned mountings thus account for the gap: they move the cameras 1.86\mrad from the dataset's calibration, for 0.14\dB of PSNR.
With each camera's constant offset removed from every variant alike, full rig refinement also beats per-image refinement (19 of 20 scenes).
It does so as well, by 1.11\mrad on all 10 PandaSet scenes, when each camera's true rotation is moved by MOISST++'s mean implied mounting, itself an estimate.

\paragraph{Controlled simulator study.}
In simulation, where the true poses and mountings are known, rig refinement leaves less held-out rotation and position error than no correction or per-image refinement in all three corrupted conditions, on all 6 scenes ($p=0.031$, after one rigid alignment per run).
We render six scenes across five towns in CARLA~0.9.15~\cite{dosovitskiy2017carla} (six cameras and a 64-beam lidar at 10\,Hz, 80 frames, every other timestamp held out) and corrupt only the input metadata, three seeds per scene.
The four conditions are no error, calibration only ($8.56$\mrad and $50.7$\,mm RMS per camera mounting), trajectory only (Ornstein--Uhlenbeck drift, $1.5$\mrad and $5.0$\,cm) and both, over 192 runs of 30k steps.
Rig refinement is initialized by planar lidar bundle adjustment and a multi-view photometric and gradient consensus with the lidar pinned.
In the rig frame, it removes 89.9\% and 90.8\% of the mounting rotation error under calibration and joint corruption, and 96.2\% and 94.8\% of the rotation and translation drift over 0.1\,s, on all 6 scenes.
It removes less of the mounting translation error (58.4\% and 62.4\%, again on all 6 scenes), which distant geometry observes more weakly.
With no error, its mountings settle at 0.86--0.88\mrad and 16.7--17.1\,mm, the same as the residual error under corruption, a floor set by resolution.

\subsection{Checks without rendering.}
\label{sec:suppl_norender}
Held-out lidar sweeps and the gyroscope do not favor the learned rig correction on the bundle-adjusted poses (\cref{tab:heldout_lidar}).
A lidar-to-image edge alignment~\cite{levinson2013automatic} favors Waymo's calibration over the learned mountings by 0.22\% [0.09, 0.37] of its score over all five cameras, against 0.82\% for random corrections of the same size.
Per camera, it favors the calibration on the side and right-front cameras.
Part of the learned correction's held-out PSNR gain thus comes from fitting the renderer (\cref{sec:suppl_perturb}).

\section{Implementation details}
\label{sec:suppl_impl}

\paragraph{Losses.}
$\mathcal{L}_{C}=0.8\,\mathcal{L}_{1}+0.2\,(1-\mathrm{SSIM})$, as in 3DGS~\cite{kerbl20233dgs}, with SSIM~\cite{wang2004ssim}.
$\mathcal{L}_{L}=0.1\,\mathcal{L}_{\mathrm{range}}+\mathcal{L}_{\mathrm{int}}+0.1\,\mathcal{L}_{\mathrm{drop}}+0.1\,\mathcal{L}_{\mathrm{los}}$ averages four terms over the rays of a training sweep: the absolute range error, the squared intensity error, the binary cross-entropy of the predicted no-return probability, and the summed opacity of the Gaussians a ray passes more than 0.8\,m before its return.
All but $\mathcal{L}_{\mathrm{drop}}$ skip the 5\% of rays with the largest range error.

\paragraph{Regularization.}
$\mathcal{L}_{\mathrm{reg}}$ holds 3DGS-MCMC's mean-opacity and mean-scale regularizers~\cite{kheradmand20243dgsmcmc}, with SplatAD's weights (0.005 and 0.001).
It also penalizes the norms of the rig pose corrections (0.01 per meter of $\mathbf{d}_k$ and 0.001 per radian of $\boldsymbol{\omega}_k$; none on the sensor extrinsics) and of the velocity corrections ($10^{-6}$ per m/s, $10^{-5}$ per rad/s).
Its actor smoothness penalty (0.09; $10^{-6}$ on consecutive capture corrections) is the squared second difference, across track knots, of how far the learned corrections move each corner of an actor's box.

\paragraph{Sky, appearance and actors.}
The sky map's transmittance $(1-\alpha)^{1.5}$ detaches the foreground opacity $\alpha$ where $\alpha>0.5$, so the sky cannot make opaque surfaces transparent.
First- and second-difference penalties ($10^{-3}$) across the 5\,Hz appearance bins regularize exposure and color drift.
Actor trajectories and corrections are defined at the training capture times and low-pass filtered at 1.5\,Hz where labels come at 2.5\,Hz or more; their time derivatives are coupled into the rolling-shutter and Doppler velocities.

\paragraph{Learning-rate decay.}
The rig pose corrections' translations and rotations share one Adam learning rate of $10^{-4}$, decayed exponentially to $5\times10^{-7}$ over 30k steps; the sensor extrinsics have their own, on the same schedule.
In \cref{tab:d1,tab:main,tab:ablations} (except the box-fitting rows), \name and the SplatAD baselines also decay the learning rates of the Gaussians' colors and opacities, the decoders and the appearance embeddings linearly to zero over the last 5{,}000 steps; the timing runs, the cross-framework SplatAD runs of \cref{sec:poses} and NeuRAD do not.
Without the decay, our reproduction of SplatAD scores 26.79, 28.66 and 27.64\dB PSNR on PandaSet, Argoverse~2 and nuScenes, within 0.24\dB of SplatAD's published 26.76, 28.42 and 27.54\dB.
The decay adds 0.29, 0.49 and 0.67\dB (10 of 10 scenes each), which is why SplatAD (reprod.) scores above the published row of \cref{tab:d1}.

\section{Component ablations}
\label{sec:suppl_ablations}
Each pose-design choice adds 0.32 to 0.67\dB, and each scene component at most 0.20\dB (\cref{tab:ablations}).
Each alternative is trained once from the same code, poses and settings and compared scene by scene with \name's two-seed row of \cref{tab:d1}.
Per-image refinement learns one correction per image, with no mounting corrections and no interpolation to each sensor's time.
Removing actor-track refinement drops its smoothness penalties, capture-time knots, label filter and velocity coupling, placing knots at the training sweeps as SplatAD does; removing the sky map restores SplatAD's random background.

\paragraph{Box fitting.}
The box-fitting rows test a step our final runs leave out: before training, it puts each labeled actor box on the road and shrinks it onto its vehicle's lidar returns.
In the ``as run'' row, the fitter skipped tracks narrower than 2.5\,m, since it tested the first box dimension, which our PandaSet, Argoverse~2 and nuScenes loaders store as the width.
The ``fitter fixed'' rows correct only this and are compared with \name using the fixed fitter.
All box-fitting rows use the base recipe (\cref{tab:runsets}).

\begin{table}[tb]
\centering
\footnotesize
\setlength{\tabcolsep}{3pt}
\begin{tabular}{lcc}
\toprule
Comparison & $\Delta$ dB [95\% CI] & Wins \\
\midrule
\multicolumn{3}{l}{\emph{Pose-design comparisons}} \\
Rig vs per-image refinement & $+0.32$ [$+0.23$, $+0.44$] & 30/30 \\
\makecell[l]{Our poses vs recorded\\(with rig refinement)} & $+0.67$ [$+0.30$, $+1.10$] & 11/20 \\
\makecell[l]{Shared vs independent\\per-sensor corrections} & $+0.56$ [$+0.39$, $+0.74$] & 30/30 \\
\makecell[l]{Rig with vs without\\mounting corrections} & $+0.42$ [$+0.35$, $+0.50$] & 30/30 \\
\midrule
\multicolumn{3}{l}{\emph{Scene-component removals: with minus without}} \\
Temporal appearance & $+0.20$ [$+0.13$, $+0.27$] & 28/30 \\
Actor-track refinement & $+0.05$ [$+0.01$, $+0.09$] & 19/30 \\
Sky map & $-0.02$ [$-0.04$, $+0.01$] & 12/30 \\
\midrule
\multicolumn{3}{l}{\emph{Combined pose pipeline}} \\
Whole pose pipeline & $+1.52$ [$+1.10$, $+1.99$] & 30/30 \\
\midrule
\multicolumn{3}{l}{\emph{Box fitting (base recipe)}} \\
Box fitting, as run & $-0.08$ [$-0.14$, $-0.02$] & 11/30 \\
Box fitting, fitter fixed & $-0.07$ [$-0.13$, $-0.01$] & 11/30 \\
\makecell[l]{Actor-track refinement,\\fitter fixed} & $-0.14$ [$-0.22$, $-0.06$] & 8/30 \\
\bottomrule
\end{tabular}
\caption{\textbf{Component ablations and pose-design comparisons} on the 30 SplatAD benchmark scenes: the mean held-out PSNR difference in\dB [95\% CI] and the scenes improved.
Pose-design rows are first minus second.
The our-poses row keeps rig refinement and covers only the 20 Argoverse~2 and nuScenes scenes, as \name trains on PandaSet's recorded poses.
Independent corrections: one per sensor, interpolated to its capture times, instead of the rig's shared correction and mountings; the mounting row keeps the shared correction and drops the per-sensor mountings.
Removals: \name minus \name without the named component; whole pose pipeline: against recorded poses and no learned correction. Box-fitting rows: \cref{sec:suppl_ablations}.}
\label{tab:ablations}
\end{table}

\paragraph{Rig refinement in SplatAD and NeuRAD.}
Rig refinement also helps other frameworks (\cref{tab:framework_refinement}).
In SplatAD on the recorded poses, it beats per-image refinement on all three datasets.
In NeuRAD, it adds 0.15\dB [0.11, 0.19] on 26 of 28 benchmark scenes ($p=3.7\times 10^{-8}$): $+0.16$, $+0.12$ and $+0.16$\dB on PandaSet (10 of 10), Argoverse~2 (7 of 8) and nuScenes (9 of 10).

\begin{table}[tb]
\centering
\footnotesize
\setlength{\tabcolsep}{2.5pt}
\begin{tabular}{lccccc}
\toprule
Dataset & PSNR$\uparrow$ & SSIM$\uparrow$ & LPIPS$\downarrow$ & $\Delta$PSNR [95\% CI] & Wins \\
\midrule
\multicolumn{6}{l}{\emph{SplatAD+: per-image refinement}} \\
PandaSet & 27.37 & 0.831 & 0.191 & & \\
Argoverse~2 & 29.46 & 0.847 & 0.247 & & \\
nuScenes & 28.73 & 0.876 & 0.262 & & \\
\midrule
\multicolumn{6}{l}{\emph{SplatAD with rig refinement, against SplatAD+}} \\
PandaSet & 27.50 & 0.835 & 0.186 & $+0.13$ [$+0.06$, $+0.19$] & 8/10 \\
Argoverse~2 & 29.91 & 0.857 & 0.232 & $+0.45$ [$+0.19$, $+0.78$] & 10/10 \\
nuScenes & 29.14 & 0.882 & 0.251 & $+0.41$ [$+0.22$, $+0.58$] & 9/10 \\
\midrule
\multicolumn{6}{l}{\emph{NeuRAD: rig vs per-image refinement}} \\
All three & \multicolumn{3}{c}{--} & $+0.15$ [$+0.11$, $+0.19$] & 26/28 \\
\bottomrule
\end{tabular}
\caption{\textbf{Rig refinement across reconstruction frameworks} on the SplatAD benchmark: held-out camera scores, and the mean PSNR gain in\dB over per-image refinement [95\% CI] with the scenes it improves.
SplatAD with rig refinement keeps SplatAD+'s recorded starting poses and interpolated held-out corrections, replacing only its per-image refinement.
Neither SplatAD setting anneals the learning rates (\cref{sec:suppl_impl}), so these SplatAD+ scores differ from those of \cref{tab:d1}.}
\label{tab:framework_refinement}
\end{table}

\paragraph{Component refinements.}
On the 16 new PandaSet scenes of \cref{sec:suppl_calib}, SplatAD+ scores 0.18\dB higher PSNR than the unregularized \name, though \name has lower LPIPS on all 16.
The cause is the unregularized sky map, whose removal gains 0.23\dB on all 16 scenes.
The component refinements of \cref{sec:suppl_impl} (foreground-detached sky compositing, regularized temporal appearance and capture-time actor tracks) keep the sky map and lead SplatAD+ there by 0.073\dB [0.005, 0.144] (10 of 16).
On the 30 benchmark scenes, they raise PSNR over the unregularized model by 0.22\dB [0.11, 0.31] on PandaSet, 0.16\dB [0.08, 0.25] on Argoverse~2 and 0.26\dB [0.12, 0.42] on nuScenes (9 of 10 on each), and by 0.45, 0.59 and 0.35\dB on actor regions (26 of 29 scenes).

\section{Track completion}
\label{sec:suppl_tracks}
Track completion keeps moving road users in the scene after their labels end.
It reaches about half of the labels we hide and, where it adds road users, raises PSNR on average without hurting the rest of the frame.

\paragraph{Method.}
Each moving track end (label speed over 0.5\,m/s) is extended at constant velocity from its last two labels until the evidence runs out, it reaches another box (the same object labeled again) or the drive ends.
At each training sweep, the box takes the shift within 0.4\,m that holds the most moving lidar returns, including radar returns with a matching ground Doppler speed.

\paragraph{Hidden-label check.}
We hide the first and last 2\,s of labels on moving tracks labeled for over 6\,s (38 nuScenes scenes, 4{,}391 labels).
Completion reaches 48\% of the hidden labels, 0.41\,m from them horizontally (median; 90th percentile 1.50\,m).

\paragraph{Rendering test.}
On 10 hard and 9 benchmark scenes, completion raises PSNR where it adds road users by 0.97\dB on average, though only on 9 of the 16 scenes where it adds any, and no other measure gets measurably worse (\cref{tab:tracks}).
\name's nuScenes rows use it on every scene.

\begin{table}[tb]
\centering
\footnotesize
\setlength{\tabcolsep}{3pt}
\begin{tabular}{lc}
\toprule
Measure & \makecell{With minus without\\{}[95\% CI], scenes up} \\
\midrule
\makecell[l]{PSNR where completion\\adds road users (dB)} & $+0.97$ [$+0.16$, $+1.96$], 9/16 \\
\makecell[l]{PSNR on road users\\both have (dB)} & $-0.04$ [$-0.13$, $+0.04$], 9/19 \\
PSNR, whole frame (dB) & $+0.02$ [$-0.08$, $+0.13$], 9/19 \\
LPIPS, whole frame & $+0.0004$ [$-0.0004$, $+0.0011$] \\
Lidar Chamfer distance & $-0.042$ [$-0.095$, $+0.005$] \\
\bottomrule
\end{tabular}
\caption{\textbf{Track completion test} on 19 nuScenes scenes (10 hard, 9 benchmark), two seeds each,
averaged per scene. Wilcoxon $p=0.30$ for the first row.}
\label{tab:tracks}
\end{table}

\paragraph{Baselines.}
SplatAD (tuned), used here and in \cref{tab:gains} to test sensitivity to SplatAD's configuration, is SplatAD's repository preset with per-image pose refinement, as in SplatAD+; the preset differs from the paper configuration in capacity, regularization, rasterizer, decoder and actor settings.
Track completion also helps the baselines where it adds road users: on the hard scenes (one seed), it adds 0.71\dB for SplatAD, 1.69\dB for SplatAD (tuned) and 0.34\dB for NeuRAD, against 0.89\dB for \name.
On whole frames, the baselines gain 0.11, 0.06 and 0.04\dB while \name loses 0.06\dB, all within noise, so the label gap may have widened \name's whole-frame lead by 0.10 to 0.17\dB.

\section{Camera and lidar evaluation}
\label{sec:suppl_benchmark}
\Cref{tab:gains,tab:main,tab:lidar} extend \cref{sec:prior}.

\paragraph{Protocol differences.}
IDSplat's and XSIM's rows in \cref{tab:d1} come from their papers, which hold out every other frame of SplatAD's scenes.
Of SplatAD's three datasets, IDSplat reports only PandaSet, and it uses SplatAD's AlexNet LPIPS, as we do.
XSIM renders at full resolution, lists nine of the ten PandaSet scenes in its appendix and does not name its LPIPS network.
Its own SplatAD run matches SplatAD's Table~1 within 0.02\dB in PSNR but reports a PandaSet SSIM of 0.804 against 0.815.
SimULi also reports only PandaSet, on SplatAD's scenes and with AlexNet LPIPS, and its released configuration holds out every other frame.
Its own SplatAD run matches SplatAD's Table~1 within 0.03\dB in PSNR, with the same SSIM and LPIPS.
Its released configuration is the variant of its Table~5 that keeps camera and lidar in a single set of Gaussians (26.39 and 26.70\dB at lidar depth weights of 0.01 and 0.001; the configuration uses 0.005), not the full method behind its 27.12\dB in \cref{tab:d1}; \cref{sec:suppl_nurec} runs it.
On Waymo, XSIM~\cite{patakin2026xsim} reports 2.74\dB over its own SplatAD run (29.80 against 27.06), against \name's 0.53\dB over SplatAD (reprod.) in \cref{tab:main}.
XSIM uses 12 other scenes, from OmniRe's split~\cite{chen2025omnire}, so the two gains are not comparable, and we have not run its public code.

\paragraph{TruckScenes cabin pitch.}
The recorded TruckScenes poses miss the pitch of the truck's cabin.
To measure how much of \name's lead this explains, we add the pitch from the cabin's IMU to the recorded ego pitch, interpolated in time, and retrain SplatAD on these poses with nothing else changed.
In runs of both methods without the learning-rate decay of \cref{sec:suppl_impl}, the unregularized \name leads SplatAD by 3.27\dB on the 10 scenes of \cref{tab:main}.
The cabin pitch raises SplatAD's PSNR by 1.80\dB (8 of 10 scenes), and \name still leads it by 1.47\dB [1.07, 1.92], on all 10.

\begin{table}[tb]
\centering
\scriptsize
\setlength{\tabcolsep}{1pt}
\begin{tabular*}{\linewidth}{@{\extracolsep{\fill}}lccccc@{}}
\toprule
Step & PSNR$\uparrow$ & SSIM$\uparrow$ & LPIPS$\downarrow$ & $\Delta$PSNR [95\% CI] & Wins \\
\midrule
\multicolumn{6}{@{}l}{\textbf{PandaSet}} \\
SplatAD (reprod.) & 27.08 & 0.820 & 0.198 & & \\
\quad + components & 27.13 & 0.820 & 0.195 & $+0.05$ [$-0.00$, $+0.12$] & 8/10 \\
\quad + per-image ref. & 27.62 & 0.834 & 0.184 & $+0.49$ [$+0.40$, $+0.58$] & 10/10 \\
\quad rig ref. instead & 27.78 & 0.838 & 0.179 & $+0.17$ [$+0.11$, $+0.22$] & 10/10 \\
\quad \textit{total} & & & & $+0.70$ [$+0.58$, $+0.85$] & 10/10 \\
\midrule
\multicolumn{6}{@{}l}{\textbf{Argoverse 2}} \\
SplatAD (reprod.) & 29.15 & 0.833 & 0.265 & & \\
\quad + our poses & 28.98 & 0.829 & 0.270 & $-0.17$ [$-0.34$, $+0.01$] & 3/10 \\
\quad + components & 29.36 & 0.837 & 0.264 & $+0.38$ [$+0.18$, $+0.64$] & 10/10 \\
\quad + per-image ref. & 29.97 & 0.850 & 0.242 & $+0.61$ [$+0.48$, $+0.73$] & 10/10 \\
\quad rig ref. instead & 30.48 & 0.861 & 0.227 & $+0.51$ [$+0.31$, $+0.77$] & 10/10 \\
\quad \textit{total} & & & & $+1.33$ [$+0.83$, $+1.95$] & 10/10 \\
\midrule
\multicolumn{6}{@{}l}{\textbf{nuScenes}} \\
SplatAD (reprod.) & 28.31 & 0.856 & 0.302 & & \\
\quad + our poses & 30.51 & 0.895 & 0.232 & $+2.20$ [$+1.70$, $+2.68$] & 10/10 \\
\quad + components & 31.02 & 0.899 & 0.227 & $+0.51$ [$+0.42$, $+0.61$] & 10/10 \\
\quad + per-image ref. & 31.56 & 0.907 & 0.213 & $+0.54$ [$+0.39$, $+0.71$] & 10/10 \\
\quad rig ref. instead & 31.86 & 0.911 & 0.204 & $+0.29$ [$+0.20$, $+0.42$] & 10/10 \\
\quad \textit{total} & & & & $+3.55$ [$+2.99$, $+4.11$] & 10/10 \\
SplatAD (tuned)$^\dagger$ & 27.66 & 0.852 & 0.275 & $-0.65$ [$-1.00$, $-0.29$] & 1/10 \\
\bottomrule
\end{tabular*}
\caption{\textbf{Where \name's lead over SplatAD (reprod.) comes from} on the SplatAD benchmark: each step adds the named change to the row above.
Our poses: those of \cref{sec:rig-refinement}, with SplatAD's settings and no learned correction. Components: actor-track refinement, the sky map, regularized temporal appearance and, on nuScenes, track completion. Rig ref. instead gives \name's row of \cref{tab:d1}.
$\Delta$PSNR: the mean change from the row above [95\% CI] and the scenes where it is positive; another order would split the lead differently (\cref{sec:suppl_ba} tests the steps ``+ our poses'' and ``rig ref.\ instead'' on separate nuScenes runs).
$^\dagger$SplatAD's repository preset (per-image refinement on the recorded poses; \cref{sec:suppl_tracks}), against SplatAD (reprod.).}
\label{tab:gains}
\end{table}

\begin{table}[tb]
\centering
\footnotesize
\setlength{\tabcolsep}{3pt}
\renewcommand{\arraystretch}{1.0}
\setlength{\aboverulesep}{0.2ex}
\setlength{\belowrulesep}{0.35ex}

\newcommand{\rsbest}[1]{\cellcolor{black!18}\textbf{#1}}
\newcommand{\rssecond}[1]{\cellcolor{black!7}#1}

\begin{tabular*}{\linewidth}{@{\extracolsep{\fill}}l cccc@{}}
\toprule
Method & PSNR$\uparrow$ & SSIM$\uparrow$ & LPIPS$\downarrow$ & FID$\downarrow$ \\
\midrule
\multicolumn{5}{@{}l}{\textbf{Hard nuScenes} (10 scenes)} \\
SplatAD (reprod.)
& 27.45 & 0.849 & 0.348 & 55.0 \\
SplatAD+
& \rssecond{29.06} & \rssecond{0.880} & \rssecond{0.288} & \rssecond{43.2} \\
NeuRAD
& 26.02 & 0.800 & 0.302 & 66.0 \\
\textbf{\name}
& \rsbest{31.12} & \rsbest{0.909} & \rsbest{0.244} & \rsbest{34.3} \\
$\Delta$PSNR / wins
& \multicolumn{4}{c}{\textbf{+2.05} [1.66, 2.53], 10/10} \\
\midrule
\multicolumn{5}{@{}l}{\textbf{Waymo} (10 scenes)} \\
SplatAD (reprod.)
& 28.89 & 0.861 & 0.353 & 65.2 \\
SplatAD+
& \rssecond{29.32} & \rssecond{0.870} & 0.335 & \rssecond{60.6} \\
NeuRAD
& 27.62 & 0.811 & \rsbest{0.286} & 62.8 \\
\textbf{\name}
& \rsbest{29.41} & \rsbest{0.871} & \rssecond{0.330} & \rsbest{57.9} \\
$\Delta$PSNR / wins
& \multicolumn{4}{c}{\textbf{+0.10} [0.02, 0.17], 9/10} \\
\midrule
\multicolumn{5}{@{}l}{\textbf{nuScenes validation} (18 scenes)} \\
SplatAD (reprod.)
& 26.77 & 0.840 & 0.352 & 78.7 \\
SplatAD+
& \rssecond{27.87} & \rssecond{0.864} & \rssecond{0.309} & \rssecond{69.2} \\
NeuRAD
& 25.63 & 0.786 & 0.329 & 82.8 \\
\textbf{\name}
& \rsbest{30.34} & \rsbest{0.903} & \rsbest{0.232} & \rsbest{41.4} \\
$\Delta$PSNR / wins
& \multicolumn{4}{c}{\textbf{+2.47} [1.93, 3.15], 18/18} \\
\midrule
\multicolumn{5}{@{}l}{\textbf{TruckScenes} (10 clips)} \\
SplatAD (reprod.)
& 25.87 & 0.852 & 0.354 & 151.4 \\
SplatAD+
& \rssecond{26.70} & \rssecond{0.865} & \rssecond{0.332} & \rssecond{138.0} \\
\textbf{\name}
& \rsbest{29.37} & \rsbest{0.895} & \rsbest{0.266} & \rsbest{88.7} \\
$\Delta$PSNR / wins
& \multicolumn{4}{c}{\textbf{+2.68} [1.34, 4.42], 10/10} \\
\bottomrule
\end{tabular*}

\caption{\textbf{Held-out camera frames beyond the SplatAD benchmark,} from our runs on the same splits.
SplatAD (reprod.) and SplatAD+ as in \cref{tab:d1}, with the camera readout direction fixed on Waymo, rendering through their learned rolling-shutter velocities.
Dark/light gray: the best/second-best values per group, ties included. Gain rows: \name's mean PSNR gain over the SplatAD variant with the highest PSNR [95\% CI] and wins.}
\label{tab:main}
\end{table}

\begin{table}[tb]
\centering
\footnotesize
\setlength{\tabcolsep}{3pt}
\begin{tabular}{llcccc}
\toprule
& Method & Depth$\downarrow$ & Int.$\downarrow$ & Drop$\uparrow$ & CD$\downarrow$ \\
\midrule
\multirow{5}{*}{PandaSet} & NeuRAD (pub.) & 0.01 & 0.063 & 96.2 & 1.90 \\
& SplatAD (pub.) & 0.01 & 0.059 & 96.7 & 1.60 \\
& LiHi-GS (pub.) & 0.01 & -- & -- & -- \\
& SplatAD (reprod.) & 0.008 & 0.059 & 96.7 & 1.75 \\
& \name & 0.007 & 0.058 & 96.7 & 1.61 \\
\midrule
\multirow{4}{*}{Argoverse 2} & NeuRAD (pub.) & 0.02 & 0.058 & 92.2 & 2.60 \\
& SplatAD (pub.) & 0.02 & 0.052 & 92.6 & 2.80 \\
& SplatAD (reprod.) & 0.017 & 0.051 & 92.9 & 2.92 \\
& \name & 0.014 & 0.050 & 92.9 & 2.84 \\
\midrule
\multirow{5}{*}{nuScenes} & NeuRAD (pub.) & 0.01 & 0.042 & 93.1 & 6.30 \\
& SplatAD (pub.) & 0.02 & 0.036 & 93.8 & 1.70 \\
& LiHi-GS (pub.) & 0.02 & -- & -- & -- \\
& SplatAD (reprod.) & 0.003 & 0.036 & 94.1 & 1.66 \\
& \name & 0.001 & 0.033 & 94.5 & 1.59 \\
\bottomrule
\end{tabular}
\caption{\textbf{Held-out lidar sweeps on the SplatAD benchmark.} Published rows (pub.) are from SplatAD's Table~2, except LiHi-GS, which reports depth only, on its project page.
Depth: median squared depth error; Int.: intensity error (RMSE); Drop: ray-drop accuracy (\%); CD: median Chamfer distance between point clouds.}
\label{tab:lidar}
\end{table}

\begin{figure*}[tp]
\centering
\includegraphics[width=\linewidth]{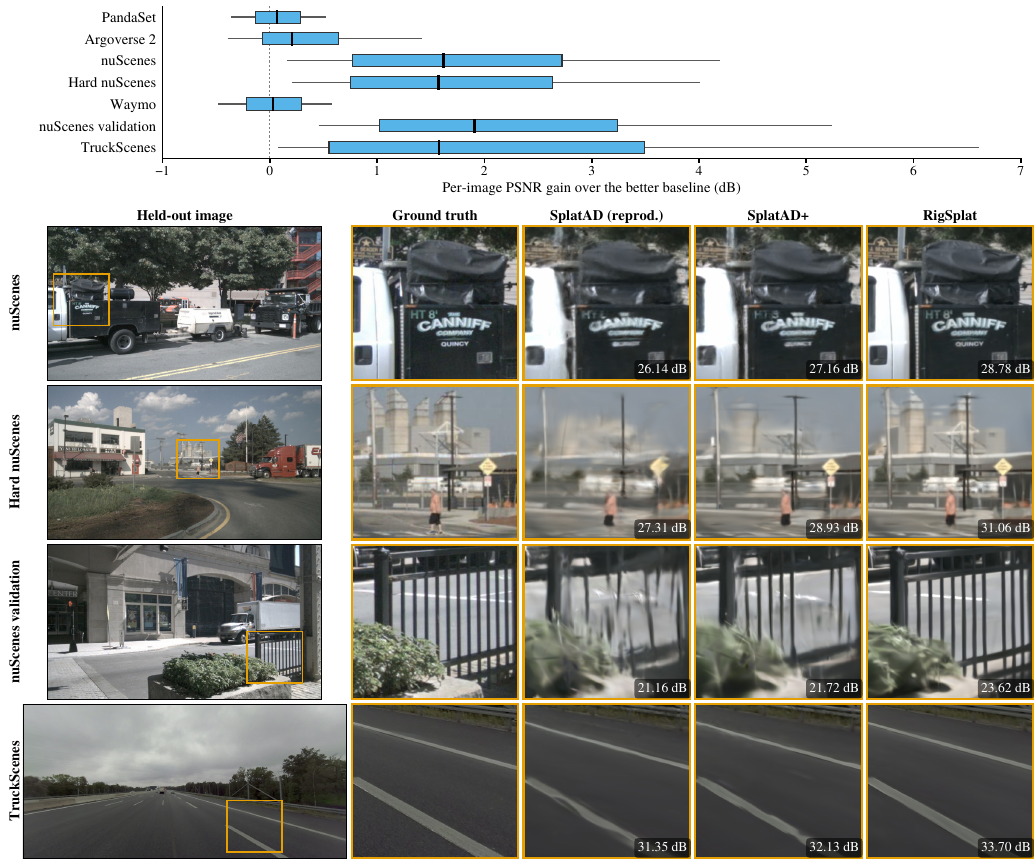}
\caption{\textbf{Typical held-out images.}
Top: \name's per-image PSNR gain over the better of SplatAD (reprod.) and SplatAD+ on each dataset, using the worse of \name's two seeds where it has two (box: the middle half of the held-out images; whiskers: the 10th to 90th percentiles; tick: the median).
Below: the held-out image at the median gain on the three nuScenes sets and TruckScenes ($+1.62$, $+1.57$, $+1.91$ and $+1.58$\dB, top to bottom); on PandaSet, Argoverse~2 and Waymo, the median images' renders look alike ($+0.07$, $+0.20$ and $+0.03$\dB) and are not shown.
Each crop is the window, a third of the frame tall, where the mean SSIM of \name and the better baseline differs most, in either direction, except on hard nuScenes, where that window falls on a truck that looks alike in all three renders and the crop is chosen by eye.
Corner values give each render's PSNR on the whole frame (\name: first seed).}
\label{fig:typical}
\end{figure*}

\begin{figure*}[tp]
\centering
\includegraphics[width=\linewidth]{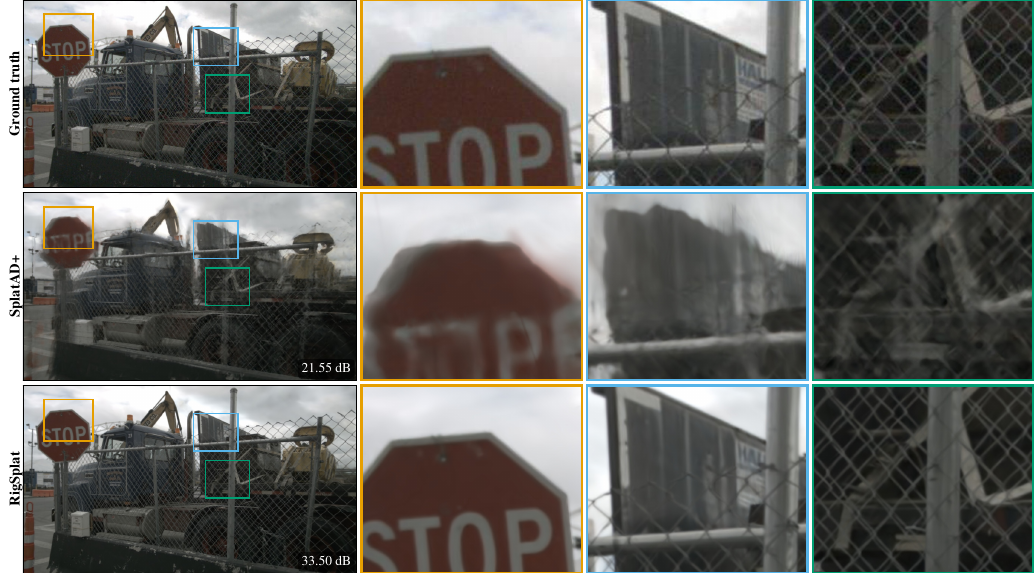}
\caption{\textbf{A large gain on nuScenes:} a held-out image of scene-0108, 6th of the 6{,}775 nuScenes held-out images by \name's gain over the better baseline (\cref{fig:typical}).
SplatAD+ doubles the stop sign, drops the pole and washes out the fence.
Rows: ground truth, SplatAD+ and \name's first seed (its second seed scores 32.54\dB on this image, and SplatAD (reprod.) 21.48\dB).
Crops are chosen by eye where the renders differ most visibly; corner values give each render's PSNR on the whole frame.}
\label{fig:wins_nusc}
\end{figure*}

\begin{figure*}[tp]
\centering
\includegraphics[width=\linewidth]{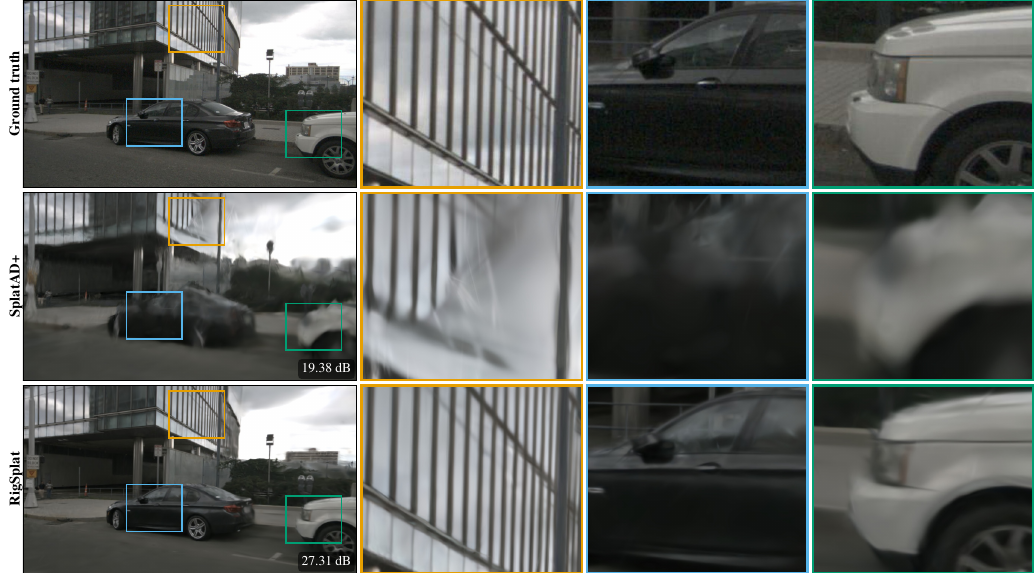}
\caption{\textbf{A large gain on hard nuScenes:} a held-out image of scene-0783, 7th of the 6{,}915 held-out images.
SplatAD+ smears the glass facade, the black sedan and the white SUV.
Rows and crops as in \cref{fig:wins_nusc}; \name's second seed scores 27.11\dB on this image, and SplatAD (reprod.) 19.38\dB.}
\label{fig:wins_nusc_hard}
\end{figure*}

\begin{figure*}[tp]
\centering
\includegraphics[width=\linewidth]{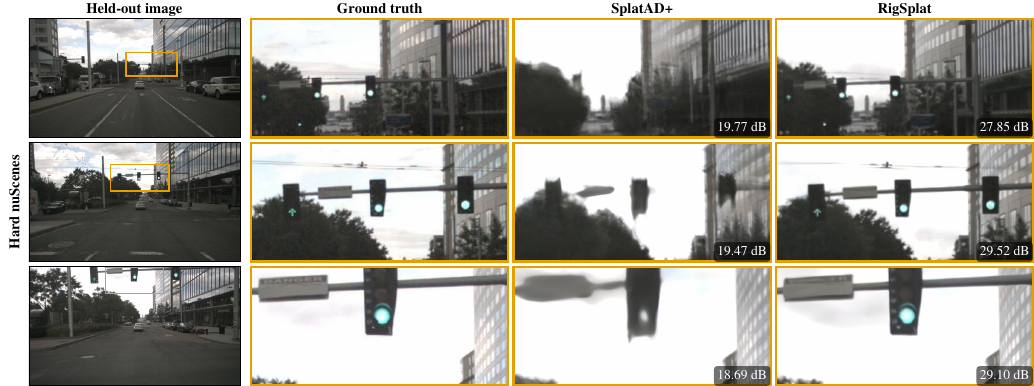}
\caption{\textbf{Traffic lights on hard nuScenes:} three held-out images of scene-0783 as the car approaches an intersection, among the quarter with the largest gains, as in \cref{fig:typical}; they rank 36th, 134th and 50th of the 6{,}915 held-out images.
SplatAD+ never reconstructs the mast arm or its signals: far away they are gone, closer the signal heads float without their lamps, and under the arm the green lamp turns white and the street sign smears.
\Cref{fig:shift_nusc} shows the second image 3\,m to the side.
Crops are chosen by eye; in each, \name's PSNR is also above SplatAD (reprod.)'s, and corner values give each crop's PSNR, \name's from its first seed.}
\label{fig:signals}
\end{figure*}

\begin{figure*}[tp]
\centering
\includegraphics[width=\linewidth]{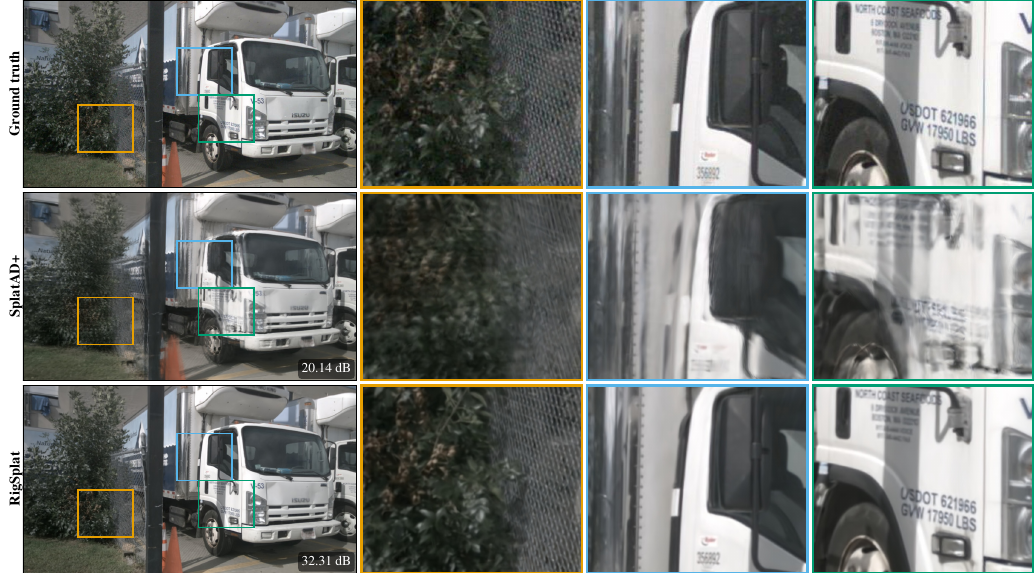}
\caption{\textbf{A large gain on nuScenes validation:} a held-out image of scene-0329, 2nd of the 4{,}332 held-out images.
SplatAD+ ghosts the truck's cab and door lettering and smears the hedge and fence.
Rows and crops as in \cref{fig:wins_nusc}; SplatAD (reprod.) scores 19.70\dB on this image.}
\label{fig:wins_nusc_val}
\end{figure*}

\begin{figure*}[tp]
\centering
\includegraphics[width=\linewidth]{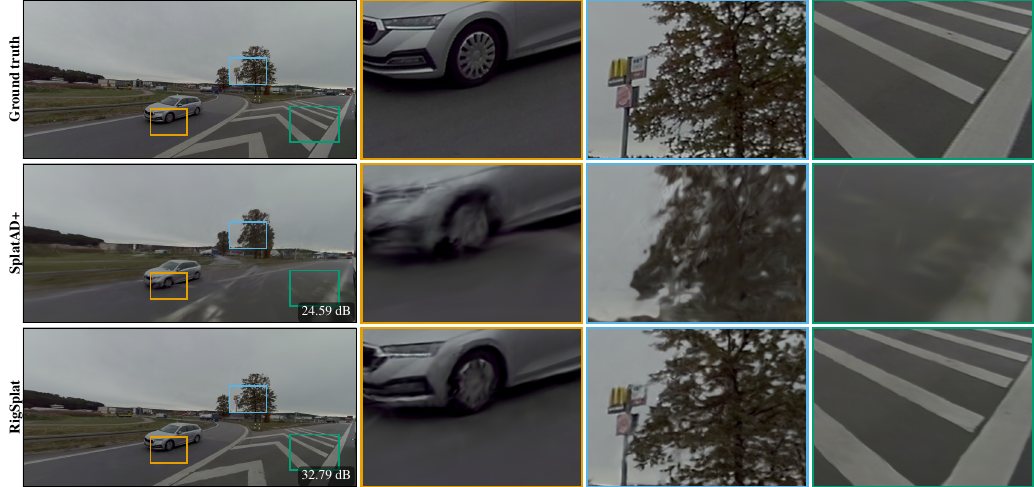}
\caption{\textbf{A large gain on TruckScenes:} a held-out image ranked 250th of the 4{,}007; 245 of the 249 above it come from one other clip, on which both baselines break down entirely.
SplatAD+ smears the car's front, turns the tree into a blob, drops the roadside signs and erases the chevrons.
Rows and crops as in \cref{fig:wins_nusc}; SplatAD (reprod.) scores 24.04\dB on this image.}
\label{fig:wins_truck}
\end{figure*}

\begin{figure*}[tp]
\centering
\includegraphics[width=\linewidth]{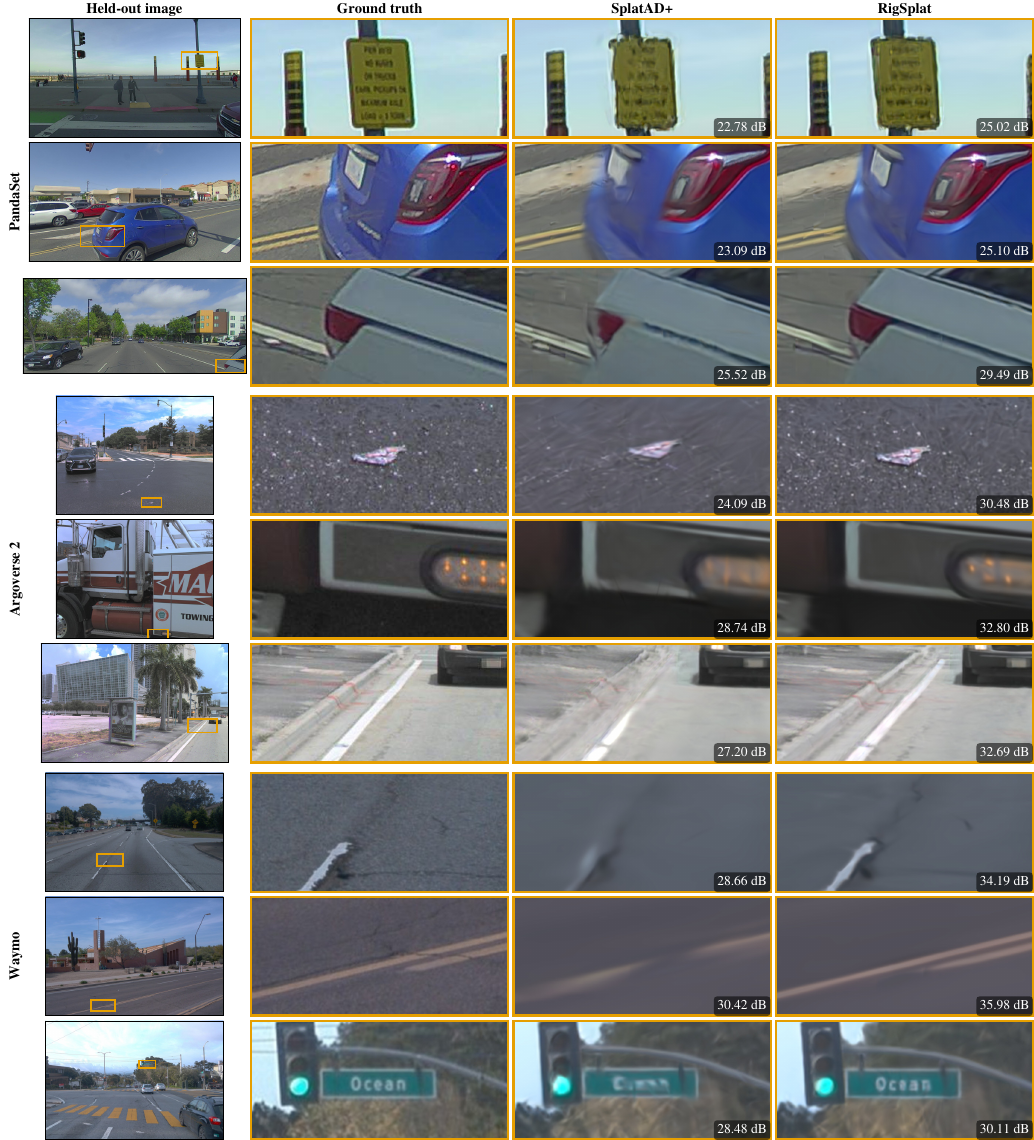}
\caption{\textbf{Details that matter for driving on PandaSet, Argoverse~2 and Waymo:} crops of nine held-out images, three per dataset, each from a different scene and from the quarter with the largest gains (\cref{fig:typical}).
On PandaSet, SplatAD+ doubles the regulatory sign, blurs an SUV's license plate and taillight and the double yellow line, and ghosts a car's taillight.
On Argoverse~2, it smears debris on the road, the tow truck's marker light and a curb with its lane line.
On Waymo, it fades the lane marking, smears the double yellow line and garbles the street sign.
Images and crops are chosen by eye where the renders differ most visibly; in each crop, \name's PSNR is also above SplatAD (reprod.)'s.
Corner values give each crop's PSNR (\name: first seed).}
\label{fig:wins_more}
\end{figure*}

\paragraph{Typical and largest gains.}
\Cref{fig:typical} shows the spread of \name's per-image PSNR gain over the better of SplatAD (reprod.) and SplatAD+ on each dataset, and the held-out image at the median gain on the three nuScenes sets and TruckScenes.
At the median, the renders look alike on PandaSet, Argoverse~2 and Waymo (gains of 0.03 to 0.20\dB), while \name is visibly sharper on the three nuScenes sets and TruckScenes (1.57 to 1.91\dB), where it leads the better baseline on 92 to 97\% of held-out images.
\Cref{fig:wins_nusc,fig:wins_nusc_hard,fig:wins_nusc_val,fig:wins_truck} show images with some of the largest gains on those four sets, and \cref{fig:wins_more} shows details that matter for driving on PandaSet, Argoverse~2 and Waymo, from the quarter of images with the largest gains.
\Cref{fig:signals} shows traffic lights on hard nuScenes, which SplatAD+ loses at one intersection from far away to right under them.

\begin{figure*}[tp]
\centering
\includegraphics[width=\linewidth]{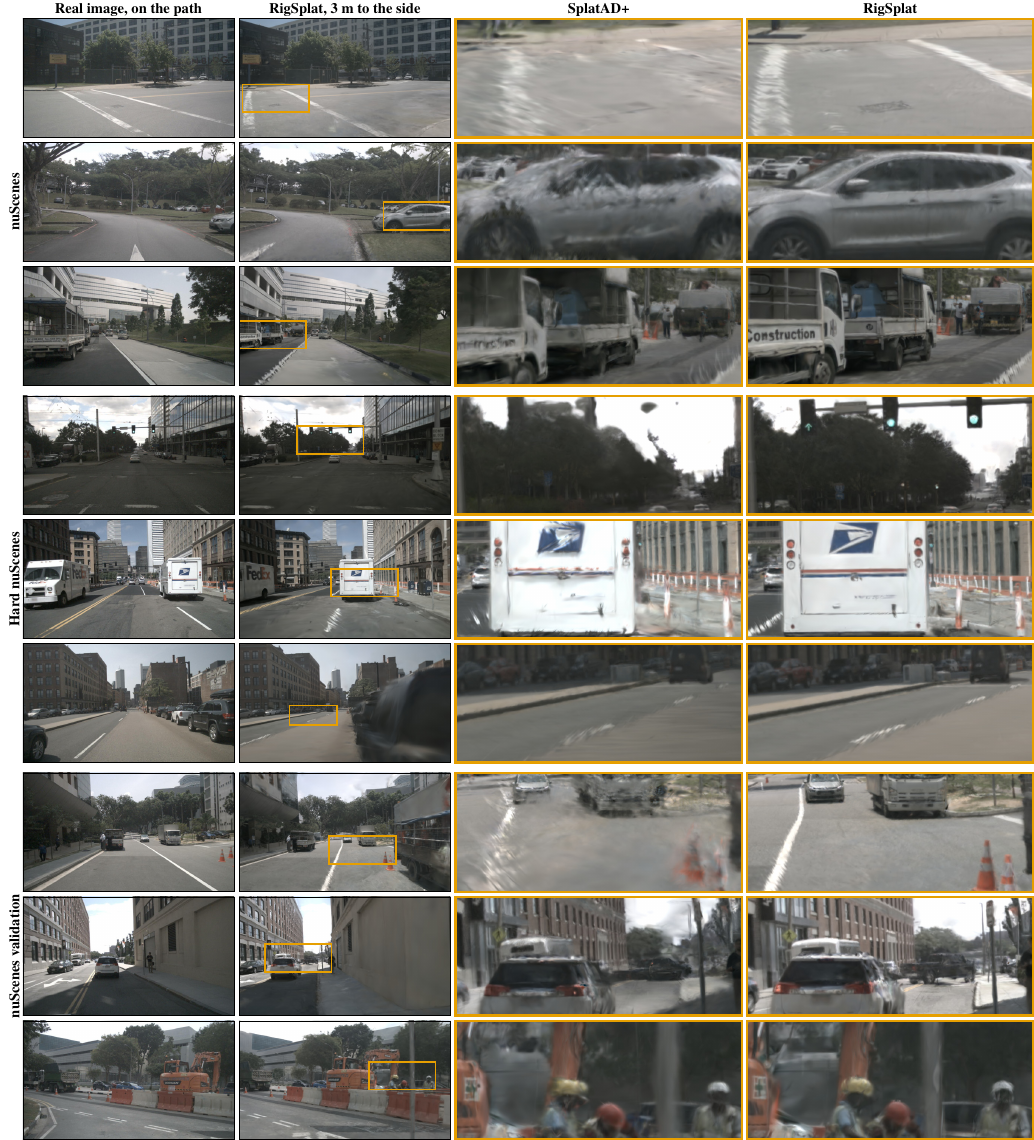}
\caption{\textbf{Renders 3\,m to the side on the three nuScenes sets:} nine held-out front-camera images, each from a different scene, with the camera moved 3\,m to the side of the recorded path, beside the real image on the path (none exists at the shifted viewpoints).
On nuScenes, SplatAD+ smears the painted lines, garbles a parked SUV and smears the construction trucks.
On hard nuScenes, it loses the traffic lights and their mast arm, smears the mail truck and the barriers, and blurs a lane line's dashes.
On nuScenes validation, it breaks up the lane line and smears the cones, blurs the SUV ahead and ghosts the excavator behind the workers.
Images and crops are chosen by eye where the renders differ most visibly, among frames where the car moves; \cref{tab:shift} scores these views with FID.}
\label{fig:shift_nusc}
\end{figure*}

\section{Radar evaluation}
\label{sec:suppl_radar}
\name's radar beats pseudo-radar on every scene and is on par with NeuRadar~\cite{rafidashti2025neuradar} in F1, while rendering faster.
\paragraph{Scoring.}
A rendered detection may match one measured detection within 5\,m, measured horizontally on nuScenes, whose radars measure no elevation.
Precision and recall are the matched shares of rendered and measured detections.

\paragraph{Count scale.}
Each scan reports $\mathrm{round}(m\sum p)$ detections, with $\sum p$ the expected number and $m$ a count scale; each pick takes the candidate with the most remaining probability and uses up $1/m$ of probability from it and its neighbors within 1.5\,m.
On held-out scans, the model expects fewer detections than the radar measures (69\% as many on the validation scenes), so at $m=1$ its precision there exceeds its recall (0.726 against 0.477).
Raising $m$ trades precision for recall, and F1 peaks on each dataset where about as many detections are reported as measured (94--101\%, at $m$ from 1.25 to 1.625).
We train with $m=1$ and score every dataset with $m=1.375$, set once by the best mean F1 over the 18 nuScenes validation scenes, where it reports 95\% as many detections as measured (precision 0.636, recall 0.567) and F1 varies by at most 0.003 from $m=1.25$ to 1.5.
Five of these scenes are also among the 20 benchmark and hard scenes on which we score radar (under another split; \cref{sec:setup}), and the radar-fusion detectors of \cref{tab:detectors} run on all 18.

\paragraph{Baselines.}
Pseudo-radar picks the radar's median number of detections per scan at random among the rendered surfaces.
\name's radar beats it by 0.241 F1 [0.198, 0.285] on the 20 benchmark and hard scenes, more in precision ($+0.29$) than in recall ($+0.21$).
The gap is 0.230 on the 15 of them outside the validation drives and 0.234 on the 18 validation scenes.
We train NeuRadar with its released code, default threshold 0.5 and a nuScenes loader we ported, on our split and poses of the 10 hard scenes.
The two are on par in F1: \name scores 0.575 and NeuRadar 0.554 ($+0.021$ [$-0.041$, $+0.087$], 5 of 10), and tuning NeuRadar's threshold per scene on the test scans, which favors it, changes the gap to $-0.014$ [$-0.057$, $+0.029$].
NeuRadar finds more of the real detections within 50\,m (recall 0.573 against 0.484; 6 of 10), while \name finds more at 50--100\,m (0.572 against 0.374) and is more precise beyond 100\,m (0.347 against 0.137), on every scene.
\name renders a scan in 14.5\,ms against NeuRadar's 17.7\,ms, faster on all 10 scenes.
Both use reduced precision: half-precision attention for \name (27.0\,ms per scan in full precision, with F1 within 0.001 on every scene) and NeuRadar's released mixed precision.
\name's times come from runs without the learning-rate decay, with the scored runs' radar model and number of Gaussians (\cref{tab:runsets}).

\paragraph{Second surfaces.}
A ray whose render reaches an opacity of 0.5 is rendered again from 8\,m past its depth, skipping the Gaussians in front.
If that pass also reaches 0.5, it adds a candidate, read together with the first surface and the gap between the two.
Second surfaces make up 38\% of the candidates that training matches to measured detections (22--54\% by scene) and raise F1 by 0.068 over two fits per scene (19 of 20 scenes), most beyond 100\,m (from 0.226 to 0.340).

\paragraph{Static radar map.}
The radar model also reads a map of the training scans' static detections, excluding the scan's own.
Over two fits per scene on the 20 benchmark and hard scenes, the map adds 0.033 F1 [0.005, 0.064], mostly in recall.
Without it, 4 of the 40 fits fall below pseudo-radar, against none with it, but averaged over its two fits, the map-free model still beats pseudo-radar on every scene and is on par with NeuRadar on the hard scenes.

\paragraph{Mount check.}
Before training, each radar's mount yaw is checked against its own Doppler on the training scans.
It is corrected where the fit is clear: an offset of at least 1$^\circ$ that explains 20\% more detections as static world than the recorded mount.
On the 20 benchmark and hard scenes, the check kept 99 of the 100 recorded mounts and turned one by 1$^\circ$.

\paragraph{Joint training.}
Training a smaller radar model together with the scene, instead of fitting ours to the finished scene, lowers held-out camera PSNR on the 10 hard scenes by 0.24\dB (9 of 10).
It also worsens SSIM (by 0.004), LPIPS (0.006), lidar intensity error (0.002) and ray-drop accuracy (0.15 points) on all 10, while lidar depth error and Chamfer distance do not change measurably.
When the comparison is repeated with box fitting and the radar mount check run on all frames, held-out ones included (\cref{tab:runsets}), the PSNR change is within noise ($-0.10$\dB [$-0.32$, $+0.14$]), and the other four metrics are again worse.
The jointly trained model has two layers and its own settings, without the second surface, the color, lidar, shape and motion inputs, or the map.

\section{Simulation and editing}
\label{sec:suppl_sim}
\paragraph{Novel viewpoints.}
\label{sec:suppl_offpath_pose}
\name has lower FID than SplatAD+ on every dataset, on the path and at every shift (\cref{tab:shift}).
\Cref{fig:shift_nusc} shows renders 3\,m to the side on the three nuScenes sets; on PandaSet, Argoverse~2 and Waymo, where FID at 3\,m falls by 2.1 to 3.1, the two methods' renders look alike.
Rig refinement alone also lowers FID: on the frames that \cref{tab:shift} scores, FID 3\,m to the side is 2.96 [2.17, 3.79] higher per scene with per-image refinement than with rig refinement, on 28 of the 30 scenes ($p=3.5\times10^{-8}$, Wilcoxon signed-rank).
The two runs, those behind the 0.43\dB of \cref{tab:poses_full}, differ only in how they refine the same odometry poses, so the comparison isolates the pose correction.

\begin{table}[tb]
\centering
\footnotesize
\setlength{\tabcolsep}{1pt}
\renewcommand{\arraystretch}{1.0}
\setlength{\aboverulesep}{0.2ex}
\setlength{\belowrulesep}{0.35ex}

\newcommand{\fidpair}[2]{%
    {\scriptsize\color{black!60}\makebox[1.8em][r]{#1}}%
    \kern0.2pt{\scriptsize\color{black!60}$\to$}\kern0.2pt%
    \makebox[1.8em][r]{\textbf{#2}}%
}

\begin{tabular*}{\linewidth}{@{\extracolsep{\fill}}lccccc@{}}
\toprule
Dataset & On path & Side 2\,m & Side 3\,m & Up 1\,m & Wins \\
\midrule
PandaSet
& \fidpair{11.2}{10.0}
& \fidpair{32.4}{30.3}
& \fidpair{42.5}{39.4}
& \fidpair{44.7}{43.0}
& 10/10 \\
Argoverse 2
& \fidpair{10.8}{9.6}
& \fidpair{26.0}{24.3}
& \fidpair{33.6}{31.5}
& \fidpair{27.6}{26.5}
& 9/10 \\
Waymo
& \fidpair{32.7}{30.8}
& \fidpair{39.0}{37.1}
& \fidpair{44.8}{42.7}
& \fidpair{48.2}{46.3}
& 8/10 \\
\midrule
nuScenes, bench.
& \fidpair{20.4}{14.1}
& \fidpair{35.2}{26.2}
& \fidpair{44.8}{33.3}
& \fidpair{45.9}{34.2}
& 10/10 \\
Hard nuScenes
& \fidpair{25.2}{19.6}
& \fidpair{37.0}{30.6}
& \fidpair{46.0}{38.4}
& \fidpair{40.6}{33.4}
& 10/10 \\
nuScenes, val.
& \fidpair{24.0}{13.2}
& \fidpair{36.7}{22.3}
& \fidpair{46.8}{29.7}
& \fidpair{40.8}{26.1}
& 18/18 \\
\bottomrule
\end{tabular*}

\caption{\textbf{FID under viewpoint shifts} (lower is better): SplatAD+ (gray) $\to$ \name (bold); Side/Up: lateral/vertical shifts of the vehicle; Wins: scenes where \name has lower FID at Side 3\,m.
FD-DINOv2 agrees in every cell.
Each FID pools a set's held-out frames (240 per scene, 234 on nuScenes validation), unlike the per-scene averages of \cref{tab:d1,tab:main}.
Frames with the car stopped (under 0.5\,m/s), where the sideways shift is undefined, are left out for both methods (up to 19\%, on Argoverse~2).}
\label{tab:shift}
\end{table}

\paragraph{Scene editing.}
Mask R-CNN~\cite{he2017maskrcnn} finds vehicles at their boxes in \name's renders almost as often as in real frames.
On the PandaSet, Argoverse~2 and nuScenes benchmarks, it finds 0.763, 0.590 and 0.741 of them in renders, against 0.765, 0.600 and 0.785 in real frames.
With the vehicle moved 2\,m, it still finds 0.734, 0.535 and 0.668, and with it turned 0.5\,rad, 0.542, 0.425 and 0.531.
Detections left where a vehicle was removed (ghosts) come to 3.2\%, 6.4\% and 2.6\%.

\paragraph{Driving system.}
On \name's renders, UniAD's~\cite{hu2023uniad} plans stay closer to its plans on the real frames than on SplatAD's or SplatAD+'s, with no more collisions than on the real frames (\cref{tab:planner}).

\begin{table}[tb]
\centering
\footnotesize
\setlength{\tabcolsep}{3.5pt}
\begin{tabular}{lcccccc}
\toprule
& & \multicolumn{3}{c}{Plan gap (m)} & L2 3\,s & Coll. \\
\cmidrule(lr){3-5}
Input frames & Scenes & 1\,s & 2\,s & 3\,s & (m) & 3\,s \\
\midrule
Real keyframes & 18 & -- & -- & -- & 1.51 & 0.79\% \\
\name & 18 & 0.14 & 0.34 & 0.64 & 1.52 & 0.63\% \\
SplatAD & 18 & 0.25 & 0.60 & 1.11 & 1.58 & 1.25\% \\
SplatAD+ & 18 & 0.22 & 0.52 & 0.96 & 1.58 & 0.80\% \\
NeuRAD & 11 & 0.19 & 0.48 & 0.92 & 1.64 & 1.55\% \\
\bottomrule
\end{tabular}
\caption{\textbf{UniAD \cite{hu2023uniad} on rendered frames,} nuScenes validation. Plan gap: the distance between UniAD's plans from
rendered and from real frames. L2 and collisions: UniAD's standard open-loop metrics.
\name, SplatAD and SplatAD+ are evaluated on the same 18 scenes; NeuRAD's aggregate results, computed over 11 scenes, are not directly comparable.}
\label{tab:planner}
\end{table}

\paragraph{Render speed.}
\name renders 5--9\% fewer camera frames per second than SplatAD and 7--10 times as many as NeuRAD (\cref{tab:runtime}).

\section{Run sets}
\label{sec:suppl_tests}
Our results come from five sets of runs, which differ in their starting poses, box fitting and learning-rate decay; \cref{tab:runsets} lists them and where each is used.

\begin{table}[!ht]
\centering
\scriptsize
\setlength{\tabcolsep}{2pt}
\begin{tabular}{@{}>{\raggedright}p{1.25cm}>{\raggedright}p{1.9cm}>{\raggedright}p{1.2cm}c>{\raggedright\arraybackslash}p{2.45cm}@{}}
\toprule
Run set & Poses & Box fitting & Anneal & Used in \\
\midrule
Final & per dataset (\cref{sec:suppl_recipes}) & none & yes & \cref{tab:d1}, benchmark rows of \cref{tab:poses}, \cref{tab:ablations} but box fitting, \cref{tab:gains,tab:main,tab:lidar,tab:planner,tab:shift}, radar F1 \\
Base & odometry, or as each row states & wide tracks & no & \name's two blocks of \cref{tab:poses_full}, unseen and hard rows of \cref{tab:poses}, box-fitting rows, FID test, joint radar training \\
Adjustment test & warm-up, before and after adjustment & wide tracks & no & \cref{sec:suppl_ba}, radar render speed \\
Perturbation & recorded, with drift and jitter added & wide tracks & no & \cref{sec:suppl_perturb} \\
Pre\-processing on all frames & as each test states & wide tracks, all sweeps & no & warm-up and track-completion tests, a repeat of joint radar training \\
\bottomrule
\end{tabular}
\caption{\textbf{\name's run sets.} Wide tracks: boxes are fitted only to tracks at least 2.5\,m wide (\cref{sec:suppl_ablations}), on the training sweeps.
Preprocessing on all frames fits the boxes to every sweep and checks the radar mounts on every scan, held-out ones included, in both runs of each comparison.
The base recipe has no nuScenes warm-up or smoothing.
Anneal: the learning-rate decay of \cref{sec:suppl_impl}.}
\label{tab:runsets}
\end{table}

\begin{table}[tb]
\centering
\footnotesize
\setlength{\tabcolsep}{4pt}
\begin{tabular}{lccc}
\toprule
Dataset & SplatAD & \name & NeuRAD \\
\midrule
PandaSet & 61.6 & 58.8 & -- \\
Argoverse 2 & 52.7 & 50.3 & -- \\
nuScenes, bench. & 82.7 & 76.3 & -- \\
Hard nuScenes & 83.3 & 77.2 & 10.3 \\
Waymo & 67.6 & 64.0 & 6.5 \\
nuScenes val. & 81.1 & 74.1 & 10.4 \\
TruckScenes & 53.5 & 49.0 & -- \\
\bottomrule
\end{tabular}
\caption{\textbf{Render speed} in camera frames per second on one H100, at each dataset's full camera resolution, from runs without annealing (\cref{sec:suppl_impl}).}
\label{tab:runtime}
\end{table}

\section{Relation to NuRec's rig calibration}
\label{sec:suppl_nurec}
NuRec~\cite{nvidia2026nurec} added a rig calibration mode, rig-calib, in its 26.09 release (September 2026) and published its source code in late October 2026.
This mode is contemporaneous with this work (\cref{tab:properties}).
We describe it from its documentation and its 26.10 source code.\footnote{\raggedright Release notes: \url{https://docs.nvidia.com/nurec/archives/26.10/release-notes/index.html}. Configuration: \url{https://docs.nvidia.com/nurec/archives/26.10/nurec/configs.html}. Code: \url{https://github.com/NVIDIA/NuRec}, branch release/26.10, files \texttt{configs/model/calib/rig\_calib.yaml} and \texttt{nurec/models/calib.py}.}

The mode learns two corrections along with the scene.
The first is a cubic B-spline correction to the rig trajectory, with a knot every 0.1\,s, bounded to 0.25\,m and 3$^\circ$ and penalized for curvature.
It is evaluated at each camera frame's start and end timestamps, and held-out frames take its value at their own timestamps.
The second is a constant correction to each camera's mounting, bounded to 0.10\,m and 3$^\circ$.
The camera corrections of each trajectory are constrained to average zero.
Lidar mountings are never corrected, since the code rejects mounting corrections for lidars.
The preset also leaves lidar poses uncorrected.
If lidar calibration is turned on, the lidar follows the same rig spline at its own timestamps.

\name differs in four ways.
It corrects the lidar mountings as well as the camera mountings, with the reference lidar's mounting fixed (\cref{sec:rig-refinement}).
Its rig correction has one value per training sweep of the reference lidar, interpolated linearly in time, rather than a spline with fixed knots.
It starts from KISS-ICP lidar odometry~\cite{vizzo2023kissicp} on most datasets (\cref{sec:suppl_recipes}), while NuRec corrects the recorded poses.
It renders radar from the reconstructed scene (\cref{sec:sensors}), while NuRec reprojects recorded radar detections with a separate tool.

NuRec reports no results on SplatAD's benchmark~\cite{hess2025splatad}, so we converted SplatAD's PandaSet scenes to NuRec's input format and ran its 26.10 source code on them with rig-calib, training and evaluating as in \cref{tab:d1}.
Like SplatAD, NuRec saw only the training frames' sweeps and boxes.
We used NuRec's PandaSet configuration without its auxiliary semantic masks.
Its per-frame bilateral grids exist only for training frames, so at held-out frames we interpolated them between the neighboring training frames, as \name's pose corrections are (\cref{sec:setup}).
SimULi's released configuration ships with NuRec's code, which lets us run a method of \cref{tab:d1} through the same pipeline, with the same settings and rig-calib added.
That configuration keeps camera and lidar in a single set of Gaussians, unlike the full method behind SimULi's row in \cref{tab:d1} (\cref{sec:suppl_benchmark}).
\name is ahead of both on every metric (\cref{tab:nurec}) and in PSNR on all ten scenes against SimULi and nine against NuRec.
Without the per-frame grids, NuRec scores 27.11\dB and SimULi 27.06\dB, and \name is ahead of both on all ten scenes.

\begin{table}[tb]
\centering
\footnotesize
\setlength{\tabcolsep}{4pt}
\begin{tabular}{lccc}
\toprule
Method & PSNR$\uparrow$ & SSIM$\uparrow$ & LPIPS$\downarrow$ \\
\midrule
NuRec, rig-calib & 27.30 & 0.837 & 0.234 \\
SimULi, single set, rig-calib & 27.25 & 0.834 & 0.225 \\
SplatAD (reprod.) & 27.08 & 0.820 & 0.198 \\
\name & 27.78 & 0.838 & 0.179 \\
\bottomrule
\end{tabular}
\caption{\textbf{NuRec with rig-calib on SplatAD's PandaSet scenes.} Held-out camera frames, as in \cref{tab:d1}: our runs of NuRec and SimULi (\cref{sec:suppl_nurec}); SplatAD (reprod.) and \name from \cref{tab:d1}.}
\label{tab:nurec}
\end{table}